%% file: main.tex
\documentclass{article}
\usepackage[T1]{fontenc}
\usepackage{microtype}
\usepackage{graphicx}
\usepackage{booktabs}
\usepackage{hyperref}
\usepackage{xurl} %

\usepackage[preprint]{icml2026}               %
\usepackage{amsmath}
\usepackage{amssymb}
\usepackage{mathtools}
\usepackage{amsthm}
\theoremstyle{plain}
\newtheorem{theorem}{Theorem}[section]
\newtheorem{proposition}[theorem]{Proposition}
\newcommand{\dn}{$\Delta$NLL}
\newcommand{\m}{$-$}
\graphicspath{{figs/}}


\icmltitlerunning{Multi-Stream Residuals Carry Their Own Bias}

\AtBeginDocument{\hypersetup{pdfsubject={}}} %
\begin{document}

\twocolumn[
  \icmltitle{Multi-Stream Residuals Carry Their Own Bias}

  \icmlsetsymbol{equal}{*}
  \begin{icmlauthorlist}
    \icmlauthor{Zijing Wu}{equal,xmum}
    \icmlauthor{Bingchen Yao}{equal,zju}
    \icmlauthor{Jing Li}{xmum}
  \end{icmlauthorlist}
  \icmlaffiliation{xmum}{Xiamen University Malaysia, Sepang, Malaysia}
  \icmlaffiliation{zju}{Zhejiang University, Hangzhou, China}
  \icmlcorrespondingauthor{Jing Li}{jing.li@xmu.edu.my}

  \icmlkeywords{residual connections, multi-stream residuals, hyper-connections, bias, mechanistic analysis, language models}

  \vskip 0.3in
]

\printAffiliationsAndNotice{\icmlEqualContribution}

\begin{abstract}
Recent language models widen the residual connection into parallel streams read through learned gates.
A small read gate is easily taken as a sign that a stream matters little.
We find the opposite in a production Gated Residual model, Qwen3.8-Flash-Next, where the stream with the lowest read gate is the most costly to stop reading.
Removing this stream's mean over tokens, which we call its constant, raises the loss by 4.09 nats, yet replacing it with a fixed vector costs only 0.08, so the constant acts largely as a bias.
The gate and write networks have no bias terms and read every stream directly, whereas the read gate limits only the block input, so a small gate does not show that a stream can be dropped.
Eight public multi-stream models and a second production model, Raon-1 mini, rely on stream constants as well.
Two experiments support this account.
In Qwen3.8-Flash-Next, skipping the 18 to 28\% of writes that are smallest relative to their stream has no measurable cost, as expected of a stream that serves as a bias and need not be written often.
In 12-layer models trained from scratch, a tenfold bias learning rate lowers held-out loss by 0.026 nats and cuts reliance on the constants by about 40\%, as expected if explicit biases can take over from the constants.
\end{abstract}

\section{Introduction}

\begin{figure}[t]\centering\includegraphics[width=\columnwidth]{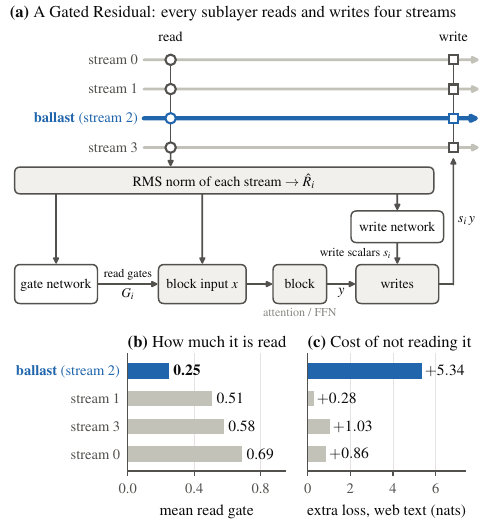}
\caption{\textbf{The least-read stream is the most costly to stop reading.} (a) A Gated Residual. In each sublayer, every normalized stream is read by the gate network, the write network and the block input. Neither network has a bias term, and no bias is added to the block input. The read gates $G_i$ weight the streams in the block input $x$, and the write scalars $s_i$ scale the block output $y$ before it is added to each stream. (b) Streams of Qwen3.8-Flash-Next by mean read gate over the analysis window (sublayers 8 to 83, Section~\ref{sec:setup}). (c) Extra loss when a stream is not read (32 web sequences).}\label{fig:teaser}\end{figure}

In a standard Transformer, all sublayers share one residual stream. Each sublayer reads the stream, computes an update, and adds it back \citep{he}. Recent architectures replace this single stream with several parallel ones. Hyper-Connections \citep{zhu} and mHC \citep{xie}, the latter used in DeepSeek-V4 \citep{deepseekv4}, learn how to read and write the streams and combine them directly through a mixing matrix at each sublayer. By contrast, the Gated Residual of Qwen3.8-Next \citep{qwen} omits this matrix and keeps four separate streams. At each sublayer, a \emph{read gate} decides how much of each stream enters the sublayer, and a \emph{write scalar} decides how much of the sublayer's output is added to each stream (Fig.~\ref{fig:teaser}a). Every stream has its own read gate, so it is natural to treat a small gate as a sign that the model barely uses that stream, and to try saving work by reading only the streams with the highest gates \citep{qwen}. This view assumes that \emph{a read gate measures how much a stream matters}.

This assumption fails in Qwen3.8-Flash-Next, a production model with 48 layers (96 sublayers) and four streams. Across the middle window of sublayers 8 to 83, one stream has the lowest mean read gate of the four, 0.25 compared with 0.51 to 0.69 (Fig.~\ref{fig:teaser}b). It is also written to the least, with a mean write scalar of 0.02 versus at least 0.23 for the others (Fig.~\ref{fig:mech}a). Both signals mark it as the stream to drop. Yet when the sublayers in this window stop reading it, the loss on web text rises by 5.34 nats per token, more than five times the increase for any other stream (Fig.~\ref{fig:teaser}c). When all 96 sublayers in the model stop reading it, the loss rises by 9.86 nats. We call this stream the \emph{ballast}. It is read least, written least and, as Section~\ref{sec:analysis} shows, holds the largest share of the bias. We ask what the model uses it for.

Existing analyses do not answer this question. \citet{qwen} observe a stream written to at the first layer and barely updated afterwards, interpreting it as a path that keeps early information. Yet they do not test this claim by intervening on a trained model. For mHC, \citet{peng} zero out pairs of streams and find that two of the four streams can largely stand in for each other. For Hyper-Connections, \citet{alimaskina} find a dominant stream. These studies treat a stream as a whole. Work on models with one residual stream suggests a possible answer. \citet{sun} find a few massive activations that can be set to their mean but not to zero, so they act as a bias. What is missing for multi-stream residuals is an analysis that separates what a stream holds constant across tokens from what varies by token, and asks how its readers rely on each.

We ask what the ballast carries and which parts of the model read it. For the first question, we split a stream into its mean over tokens, which we call its \emph{constant}, and the remaining token part. Following the test of \citet{sun}, we compare removing the constant against replacing it with a fixed vector calibrated on separate text. On web text, removal costs 4.09 nats per token, whereas the fixed vector costs only 0.08. The model therefore uses this mean largely as a fixed offset. For the second question, a stream is read in three places. It feeds the network that computes the read gates, the network that computes the write scalars, and the block input (the input of the sublayer itself). All three depend on the constant. The two networks need little else from the ballast. Replacing the whole ballast stream with a fixed vector at those two networks raises the loss by only 0.02 nats. These networks have no bias terms, so any default offset in their outputs has to come from their input, and the ballast provides the largest share of it. Therefore, the magnitude of a read gate does not measure a stream's overall importance, since it only controls what enters the block input. The gate and write networks read every stream directly. Even at the block input, a small gate still lets through both the constant and the token part that the sublayer relies on, which is why zeroing that gate alone is so costly. Relying on a constant is not specific to multiple streams. A single-stream model that we train from scratch also relies on a constant (Section~\ref{sec:early}). What multiple streams add is a second kind of reader, which takes the constant directly and bypasses the read gates.

These findings suggest two tests. First, a stream that serves as a bias has to stay steady, so the writes into it should be small relative to the stream and safe to skip. Second, stream constants may stand in for explicit biases that are missing or too small. If so, enlarging the explicit biases should reduce reliance on these constants and match or lower the loss. We make three contributions.

\begin{itemize}\setlength{\itemsep}{1pt}
\item \textbf{Mechanism.} In Qwen3.8-Flash-Next, the stream with the lowest read gate and the smallest writes is the most costly to stop reading. Its constant serves as a bias for the gate and write networks, which have no bias terms of their own. The block input relies on both the constant and the token part. Eight smaller public HC and mHC models also depend on stream constants, and removing all four constants costs at least 5.06 nats in each. Yet only in 2 of them is the stream with the lowest read weight the most costly to stop reading. In a second production model with static gating biases, Raon-1 mini, removing the constant of the least-read stream costs 90\% as much as removing all four.
\item \textbf{Inference test.} In Qwen3.8-Flash-Next, the 18 to 28\% of writes that are smallest relative to their stream can be skipped with no measurable increase in loss and no measurable change in accuracy at the same thresholds, whereas skipping the same number of writes chosen by the smallest read gates raises the loss. We use this rule to test our explanation, not as a decoding speedup.
\item \textbf{Training test.} In Gated Residual models trained from scratch with explicit bias terms, the gate and write biases stay small at the default learning rate. Raising the bias learning rate lowers held-out loss in 12-layer and 24-layer models. It cuts reliance on stream constants in the 12-layer models, and in the 24-layer models once the rate is a hundredfold. At a hundredfold rate, a rarely written stream still forms, but its constant is nearly unused.
\end{itemize}

\section{Related Work}
\label{sec:related}

\paragraph{Multi-stream residuals and how they are used.}\looseness=-1 Recent architectures that replace the single residual path with parallel streams or related generalized designs form a growing family \citep{zhu,xie,kimi,simplehc,xhc,msar,qwen}. \citet{qwen} report a branch that is written to early and then carried across depth (their ``long-range branch'') in each of five Gated Residual checkpoints. They also note that the static terms in the routing operators contribute negligibly, and that reading only the two branches with the highest gate values during training degraded quality after post-training despite little change in pre-training loss. Both observations are consistent with our account, although their report does not examine a constant across tokens. Other studies find a dominant stream in Hyper-Connections whose streams start as identical copies \citep{alimaskina}, functional redundancy and asymmetry under pairwise ablation \citep{peng}, concentrated read and write routing in mHC \citep{zhao}, and a persistent stream that preserves early token representations in diffusion language models \citep{diffms}.

\paragraph{Input-independent state and implicit biases.} Massive activations act as bias terms and disappear when attention is given explicit biases \citep{sun}. Attention sinks absorb excess attention mass and behave as key biases \citep{xiao,gu}. Vision Transformers repurpose background patches as registers \citep{darcet}. Closer to multi-stream models, a model given a protected second stream still rebuilds the massive activation inside it \citep{ledger}. Closest to our mechanism, \citet{tuomi} shows that MLP gate thresholds are set by coupling to a carried mean direction in the residual stream. We apply the test of \citet{sun}, comparing zeroing against mean replacement, to whole streams rather than to individual activations. Unlike a massive activation, our constant spans all tokens and many coordinates, and is read directly by the gate and write networks of the residual connection. In our small models, explicit biases trained at a hundredfold learning rate remove most of the reliance on stream constants, but a rarely written stream still forms (Section~\ref{sec:early}).

\paragraph{Skipping computation and early information.} Layers or feedforward blocks can be skipped according to how little they change their input \citep{shortgpt,ffnskip}, and gates can be trained to skip computation per token \citep{radial,gateskip}. Our rule based on relative write size (Section~\ref{sec:wthr}) belongs to this family. We explain why it selects the right writes in a Gated Residual model and why selecting writes by the read gate does not. A second line of work gives later layers access to early representations, including DenseFormer \citep{denseformer}, DeepCrossAttention \citep{dca}, and value residual learning \citep{valueres}. Reserving one stream for early sublayers is a restricted case of this design. We do not propose it as a method. A stream holding only a fixed vector gives the same gain, and explicit biases trained at a higher learning rate reach a lower mean loss than the reserved four-stream model (Section~\ref{sec:early}).

\section{Preliminaries}
\label{sec:setup}

\begin{figure*}[t]\centering\includegraphics[width=0.96\textwidth]{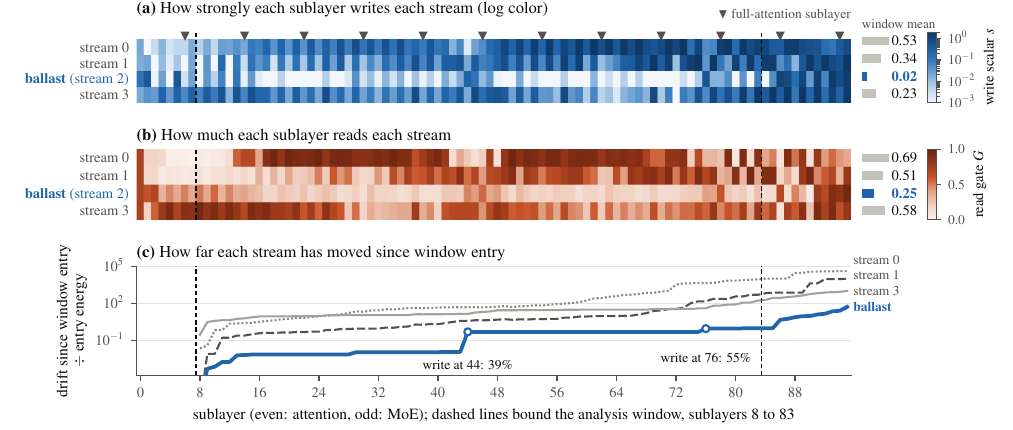}
\caption{\textbf{Anatomy of the ballast in Qwen3.8-Flash-Next} (96 sublayers, four streams, token means over web and chat text). (a) The ballast (stream~2) is written with a mean scalar of 0.02 inside the analysis window (dashed lines, sublayers 8 to 83, window means on the right), against 0.23 to 0.53 for the others. (b) It is also read least, 0.25 against 0.51 to 0.69. Triangles above (a) mark the full-attention sublayers. At two of those in the window, sublayers 46 and 78, the ballast has the highest gate of the four streams. (c) Mean squared distance of each stream from its state at window entry, divided by its energy at entry. At the end of the window (right dashed line, sublayer 83), the ballast has moved by 0.97 of its entry energy and the other streams by 169 to 8{,}652. Circles mark the two large writes, labeled with their shares of the write energy the ballast receives in the window (94\% together).}\label{fig:mech}\end{figure*}

\paragraph{The Gated Residual.} The state consists of $n$ streams of width $d$. In Qwen3.8-Flash-Next, every stream is initialized to the token embedding, with $n=4$ and $d=2560$. A layer has an attention sublayer followed by a feedforward sublayer, where each has its own gate and write networks. Before a sublayer, each stream $R_i$ ($i=0,\dots,n-1$) passes through its own RMS norm with a learned gain, giving $\hat R_i$. Let $v\in\mathbb{R}^{nd}$ be the concatenation of $\hat R_0,\dots,\hat R_{n-1}$. Then, for every token,
\begin{align}
G&=\sigma\!\big(W_u\,\phi(W_d\,v/n)\big), & x&=\frac1n\sum_{i=0}^{n-1} G_i\odot\hat R_i,\notag\\
s&=2\,\sigma(W_w\,v/n), & R_i&\leftarrow R_i+s_i\,y,
\label{eq:gr}
\end{align}
where $\sigma$ is the sigmoid function, $\phi$ is SiLU, $G\in\mathbb{R}^{nd}$ is split into the read gates $G_0,\dots,G_{n-1}\in\mathbb{R}^d$, $s_i$ is the write scalar of stream $i$, $x$ is the block input, and $y$ is the block output. The gate network ($W_d\in\mathbb{R}^{r\times nd}$, $W_u\in\mathbb{R}^{nd\times r}$, $r=d/8$) and the write network ($W_w\in\mathbb{R}^{n\times nd}$) have no bias terms. Both read all normalized streams directly rather than through the read gates. We refer to them as \emph{the two networks}. Together with the block input, they form the three \emph{readers} of the state. We refer to the update $s_i\,y$ of each (sublayer, stream) pair as a \emph{write}.

\paragraph{Model, data, and metrics.} Qwen3.8-Flash-Next has 48 layers and thus 96 sublayers. Layers and sublayers are indexed from 0. Even sublayers are attention and odd ones are mixture-of-experts (MoE) feedforward blocks. Every fourth layer uses full attention. The remaining layers use linear attention. The model also adds a per-layer embedding, which contains an n-gram embedding, at the start of layer 1 (before sublayer 2). All our window interventions act after this point. We run the model under teacher forcing on 64 sequences of 2{,}048 tokens, comprising 32 web documents (\emph{web}) and 32 reasoning traces (\emph{chat}). Results are reported as web / chat, and a single number refers to web text. The cost of an intervention is the change in negative log-likelihood, \dn, in nats per token. Intervals are 95\% confidence intervals from a paired bootstrap over sequences, computed separately for web and chat. Accuracy is measured on 3{,}644 multiple-choice questions (3{,}000 from MMLU \citep{mmlu} and 644 from ARC-Challenge \citep{arc}), always compared against the original model evaluated in the same run (Appendix~\ref{app:eval}).

\paragraph{Decomposition and interventions.} The \emph{energy} of a stream is its mean squared norm before normalization, $\mathbb{E}_t\|R_{i,t}\|^2$. At each sublayer, we decompose each token state as $R_{i,t}=m_i+\tilde R_{i,t}$. Here $m_i$ is the mean of $R_{i,t}$ over all tokens of the calibration sequences in the unmodified model. It is a single vector per stream and sublayer, which we call the \emph{constant}. The term $\tilde R_{i,t}$ is the \emph{token part}. Interventions modify only the inputs fed to the readers, never the stored state. \emph{Not reading} sets a stream's read gate to zero, which removes it from the block input. The two networks still read it. \emph{Removing the constant} subtracts $m_i$ before normalization when it acts on the two networks or on all readers. When this intervention acts on the block input alone, we subtract the normalized and gated contribution of the constant after normalization, so that normalization does not enlarge the token part (Appendix~\ref{app:ablate}). \emph{Mean ablation} keeps the constant and discards the token part, whereas \emph{resampling} keeps the constant and shuffles the token part across tokens. \emph{Folding} replaces the stream at the two networks and the constant's term at the block input with fixed vectors computed on the calibration sequences (Appendix~\ref{app:ablate} gives the exact form). These interventions act inside a window of sublayers 8 to 83, which excludes the first eight and the last twelve sublayers, where the ballast is written more often. Not reading the ballast costs more than not reading any other stream in every window that covers the middle of the network, although the size of the cost depends on the window (Appendix~\ref{app:eval}). Calibration uses either all 64 sequences or one half of them. In split evaluations the reported results come from the remaining half (the \emph{held-out} sequences), unless a caption states otherwise.

\paragraph{Write size and traffic.} The \emph{relative write energy} of sublayer $\ell$ into stream $i$ is
{\predisplaypenalty=0\setlength{\abovedisplayskip}{3pt}\setlength{\belowdisplayskip}{3pt}%
\setlength{\abovedisplayshortskip}{3pt}\setlength{\belowdisplayshortskip}{3pt}%
\begin{equation}
e_{\ell,i}=\frac{\mathbb{E}_t\big[(s^{\ell}_{i,t})^2\,\|y^{\ell}_t\|^2\big]}{\mathbb{E}_t\,\|R^{\ell}_{i,t}\|^2},
\label{eq:e}
\end{equation}}%
where $R^{\ell}_{i,t}$ is the stream state entering sublayer $\ell$. The \emph{relative drift} of a stream is the mean squared norm of its change from window entry, divided by its energy at entry. Residual traffic per token counts one read of the state for the three readers plus one read and one write for the update, totaling 5{,}898~KB per forward pass at two bytes per value. Each skipped write avoids the update read and write for one stream, saving 10.24~KB.

\section{Analysis of the Ballast Stream}
\label{sec:analysis}

In this section, we first identify the ballast stream (Section~\ref{sec:inversion}), then examine what it carries (Section~\ref{sec:bias}) and which readers rely on its constant (Section~\ref{sec:readers}). In Section~\ref{sec:public}, we turn to other multi-stream models.

\subsection{The Stream with the Lowest Read Gate Is the Most Costly to Stop Reading}
\label{sec:inversion}

\begin{figure*}[t]\centering\includegraphics[width=0.96\textwidth]{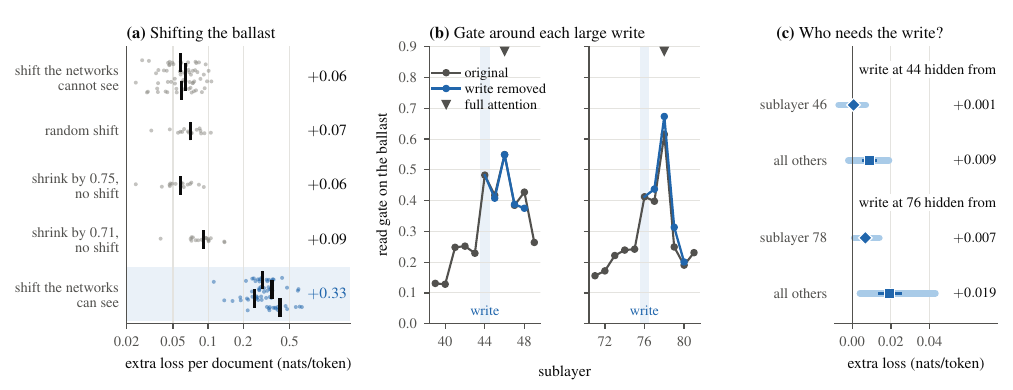}
\caption{\textbf{Three interventions on the ballast.} (a) A fixed vector with the norm of the constant is added to the ballast, alongside two controls that shrink the normalized stream by 0.75 or 0.71 without shifting it. Each dot represents one of 16 web documents held out from calibration, on a log scale. Vertical bars mark the mean of each draw, with printed numbers giving the mean across draws. A shift in the null space of the gate and write networks costs about as much as shrinking by 0.75, but a shift in their row space costs on average more than five times as much. (b) Mean read gate on the ballast around each large write. The read gate peaks at the full-attention sublayer (triangle) two sublayers after each write, and the peak remains when the write is removed (blue line). Values are token means. (c) Extra loss on web text when a large write is hidden only from the following full-attention sublayer (sublayer 46 or 78) or from every other reader, showing the mean (diamond for the single sublayer, square for all other readers), 95\% paired bootstrap interval (dark), and range over documents (light).}\label{fig:causal}\end{figure*}

\paragraph{Identifying the stream.} Inside the window, stream~2 has the smallest write scalars and the lowest read gate (Fig.~\ref{fig:mech}a,b). It has a mean write scalar of 0.022, compared with 0.53, 0.34, and 0.23 for the other streams, as well as the lowest mean read gate of the four at 0.25. Although its read gate ranks lowest in 53 of the 76 window sublayers, it carries the largest energy. At window entry, its energy is 3.41, versus 0.04 to 0.44 for the other streams, with 58\% of that energy lying in the constant. The first two sublayers write to this stream with scalars of 0.13 and 0.42, whereas the other streams receive at most 0.04 at those sublayers. We call stream~2 the ballast. It matches the stream in \citet{qwen} that is populated in the first layer and then persists across depth. An exact additive decomposition of the constant at window entry, over all 64 sequences, attributes 76\% to the two sublayers of layer 0, 19\% to sublayer 5, and 6\% to the per-layer embedding of layer 1, which contains the n-gram embedding. The mean of the token embeddings contributes $-1.6\%$ (Appendix~\ref{app:anatomy}).

\paragraph{How the ballast stays steady.} The ballast remains steady for two reasons. Its write scalars stay near zero, and its large norm keeps any incoming writes small relative to the stream. Its relative drift over the window is 0.97, compared with 169, 494, and 8{,}652 for the other streams (Fig.~\ref{fig:mech}c). Of the write energy it receives inside the window, sublayer 44 supplies 39.2\% and sublayer 76 supplies 54.9\%. The other 74 sublayers share the remaining 5.9\%. Each of these two writes is followed two sublayers later by a full-attention sublayer with an unusually high read gate on the ballast, but neither write is specific to that sublayer or raises that gate (Fig.~\ref{fig:causal}b,c, Appendix~\ref{app:anatomy}).

\paragraph{Cost of each ablation.} Table~\ref{tab:ablate} (Appendix~\ref{app:ablate}) applies the four ablations of Section~\ref{sec:setup} to each stream in turn. Not reading the ballast costs +5.34 / +6.45 nats, compared with at most +1.03 / +0.49 for any other stream. Not reading acts only at the block input, so the blocks depend on what the ballast passes through its read gate. The size of this cost depends on the window. In sublayers 16 to 79, where the ballast has the lowest gate in 50 of 64 sublayers, not reading it costs +1.65 / +2.53 nats, against at most +0.70 / +0.43 for any other stream (Appendix~\ref{app:eval}). Selecting streams by read gate fails on downstream tasks as well. Reading only the three streams with the highest read gates, chosen for every token at every sublayer, lowers accuracy on the 3{,}644 questions by 8.1 percentage points (95\% confidence interval 6.9 to 9.2, Appendix~\ref{app:eval}). The other three ablations act on all readers to separate the constant from the token part. Removing the constant places the ballast first by a wide margin (+4.09 versus at most +0.53). Resampling keeps the constant while replacing the token part with that of other positions, still costing far more on the ballast than on any other stream (+4.56 versus +1.77 for stream~3). Mean ablation is the only intervention that keeps the constant without inserting mismatched token parts. Under mean ablation, the ballast and stream~3 incur nearly the same cost on web text (+1.69 versus +1.62). Discarding the token part alone thus does not clearly set the ballast apart, whereas removing its constant does, so we next examine what that constant does.

\subsection{What the Ballast Carries}
\label{sec:bias}

\begin{table}[t]
\caption{\textbf{Removing the ballast's constant costs 4.09 nats. A fixed vector in its place costs 0.08.} \dn{} web / chat inside the window. Runs A and B are scored on all 64 sequences, and removing the constant costs +4.09 / +6.05 and +4.03 / +5.99 in them. Run A estimates the constant on all 64 sequences and run B on the 32 calibration sequences. The negation and scaling rows come from separate runs with the configuration of B. Run H is scored on the 32 held-out sequences. In the first block of rows every reader sees the change, and in the middle block one kind of reader at a time. In the last block a fixed vector replaces the whole stream at the two networks, and a fixed bias replaces the constant's term at the block input.}
\label{tab:readers}
\begin{center}
\begin{small}
\setlength{\tabcolsep}{4pt}
\begin{tabular}{@{}lcc@{}}
\toprule
What the readers see of the ballast & \begin{tabular}[c]{@{}c@{}}\dn{}\\(web / chat)\end{tabular} & Run\\
\midrule
Original & 0 & \\
Constant removed & +4.09 / +6.05 & A\\
Constant negated & +10.33 / +11.07 & B\\
Constant scaled by 0.75 to 2 & $\le$\,+0.05 / +0.03 & B\\
Constant scaled by 0.25 & +1.57 / +1.89 & B\\
Orthogonal vector in place of constant & +4.67 / +6.24 & B\\
Whole stream set to zero & +8.87 / +9.57 & B\\
\midrule
Constant removed, gate networks only & +6.10 / +5.62 & B\\
Constant removed, write networks only & +2.94 / +4.81 & B\\
Constant removed, block input only & +0.98 / +0.36 & B\\
\midrule
Fixed vector for the two networks & +0.02 / +0.02 & H\\
Fixed bias at the block input & +0.06 / +0.01 & H\\
\textbf{Both (folded everywhere)} & \textbf{+0.08 / +0.02} & H\\
\bottomrule
\end{tabular}
\end{small}
\end{center}
\end{table}

\paragraph{Removal versus a fixed vector.} Since the ballast changes little across sublayers while carrying most of its energy in the constant, the readers may rely on that constant simply as a fixed offset. As in \citet{sun}, we test this by comparing two interventions (Table~\ref{tab:readers}). Removing the ballast's constant costs 4.09 nats. Folding it, which replaces the stream at the two networks and the constant's term at the block input with fixed vectors from separate calibration sequences (Section~\ref{sec:setup}), costs only 0.08 nats. Folding is scored on the 32 held-out sequences, on which removal costs 4.00 nats (Table~\ref{tab:joint}). On web and chat text, a fixed offset thus serves the readers almost as well as the constant itself. On the 3{,}644 questions, removing the constant lowers accuracy from 88.69\% to 24.89\%, whereas folding keeps it at 85.13\%. Outside the calibration text a fixed offset still recovers most of the damage. On code and Chinese text, folding costs 0.37 and 0.15 nats, against 5.04 and 3.95 for removal (Appendix~\ref{app:eval}). Unlike a massive activation \citep{sun}, the constant is not confined to a few positions or coordinates. As a mean over all tokens, it is present at every position. Of the 2{,}560 coordinates, the 16 largest hold only 20\% of its energy, and removing those costs +0.02 / +0.00 nats (Appendix~\ref{app:anatomy}).

\paragraph{Sensitivity to direction and scale.} The direction of the constant matters. Negating it costs more than removing it (+10.33 versus +4.03 nats). Replacing it with an orthogonal vector of the same norm costs +4.67 nats. The scale matters much less. Multiplying the constant by a factor from 0.75 to 2 changes the loss by at most 0.05 nats. The loss rises appreciably only when the constant is shrunk further, by 1.57 nats at a factor of 0.25. The reason is that each stream is normalized before it is read. With 62\% of the energy in the constant on average over the window, Proposition~\ref{prop:scale} (Appendix~\ref{app:proofs}) predicts that doubling the constant scales its normalized amplitude to only 1.18 times its original value. Halving it lowers that amplitude to 0.68. Measured directly on the unmodified forward pass, the two factors are 1.13 $[1.12,1.13]$ and 0.70 $[0.69,0.71]$ (Appendix~\ref{app:proofs}).

\paragraph{The token part.} The token part of the ballast is used as well. Keeping the constant while discarding the token part (mean ablation) costs +1.69 / +1.33 nats (Table~\ref{tab:ablate}). Much of this signal records token identity at each position. Replacing the token part with the mean for the same token ID, computed on the calibration sequences, costs only +0.25 / +0.08 nats on the held-out sequences (Appendix~\ref{app:ablate}).

\paragraph{The constants of the other streams.} The ballast does not hold all of the bias. Removing the constant of stream 0, 1, or 3 alone costs at most 0.53 nats (Table~\ref{tab:ablate}), with the three individual costs summing to 0.79 / 0.13 nats. Removing all three together while keeping the ballast's constant costs +2.98 / +1.09 nats (Table~\ref{tab:joint}, Appendix~\ref{app:ablate}). This is nearly four times the sum on web text and more than eight times on chat. The constants of these three streams point in similar directions, with pairwise cosines from 0.44 to 0.58. This alignment may allow the other two streams to largely stand in when one is removed. By contrast, the ballast's constant points away from all three, with cosines from $-0.44$ to $-0.23$. In Table~\ref{tab:joint}, which uses the run B setup of Table~\ref{tab:readers}, removing all four constants costs +9.88 / +10.95 nats. This exceeds the sum of removing the ballast's constant (+4.03 / +5.99 in Table~\ref{tab:joint}) and removing the other three (+2.98 / +1.09). On web text, keeping only the ballast's constant thus recovers 70\% of this damage. Keeping only the other three recovers 59\%. The two shares overlap, so they do not add up to one. The ballast holds the largest share of the bias, one that the other streams cannot replace. Together, the other three streams nonetheless hold a substantial share that removing them one at a time does not reveal.

\subsection{Which Readers Use the Constant}
\label{sec:readers}

\paragraph{All three readers depend on the ballast's constant.} We remove the ballast's constant for one reader at a time (Table~\ref{tab:readers}, middle block). The cost is 6.10 nats for the gate networks alone, 2.94 nats for the write networks alone, and 0.98 nats for the block input alone. Each reader thus depends on the constant, but these three numbers should neither be ranked nor added. For the two networks, the constant is subtracted before normalization, which enlarges the remaining part of the stream. At the block input its term is subtracted after normalization. Mismatch between readers can also cause more harm than removing the constant everywhere. Removing the ballast's constant for both networks together costs 5.88 nats, exceeding the 4.03-nat cost of removing it for all readers in the same run (Appendix~\ref{app:ablate}).

\paragraph{What each reader needs.} The two networks need almost nothing else from the ballast. Feeding them a fixed vector instead of the whole ballast stream eliminates all information that varies by token, but the loss rises by only 0.02 nats (Table~\ref{tab:readers}). Replacing all four streams with fixed vectors at the two networks removes all variation across tokens from their inputs inside the window, raising the loss by 0.56 / 0.12 nats (Table~\ref{tab:joint}). This cost is small compared with removing the ballast's constant at the same two networks (5.88 / 8.11 nats, Appendix~\ref{app:ablate}) or removing all four constants from all readers (9.88 / 10.95 nats, Table~\ref{tab:joint}). The two networks thus draw most of what they need from the constants, relying to a smaller extent on the token parts of the other streams. The block input needs more. A fixed bias in place of the constant's term costs 0.06 nats there (Table~\ref{tab:readers}), showing that the constant serves as a bias at the block input as well. However, the block input also relies on the token part, so removing both by not reading the ballast costs far more (5.34 nats, Section~\ref{sec:inversion}).

\paragraph{Why the two networks need a constant.} Neither network has a bias term in Eq.~\eqref{eq:gr}, which yields the following baseline (proof in Appendix~\ref{app:proofs}).

\begin{proposition}[Baseline]\label{prop:base}
Let $v=\bar v+\tilde v$ be the concatenated normalized state in Eq.~\eqref{eq:gr}, with $\bar v$ its mean over tokens. For any weights, three properties hold. (i) When $v=0$, the outputs are $G\equiv\tfrac12$ and $s\equiv1$. (ii) The mean write logit is exactly $W_w\bar v/n$. (iii) The mean read logit equals $W_u\phi(W_d\bar v/n)$ plus a remainder of second order in $\tilde v$.
\end{proposition}

Thus, when the normalized state has zero mean ($\bar v=0$), the mean write logit is exactly zero. Producing any nonzero mean write logit, including the strongly negative logit that keeps the ballast's write scalar near zero, strictly requires a nonzero mean in the normalized state. For the read gate network, the leading term $W_u\phi(W_d\bar v/n)$ likewise vanishes at $\bar v=0$, leaving only the second-order remainder from token variation to shift the mean read logit away from zero. In Qwen3.8-Flash-Next, the mean write logit of the ballast over the window is $-8.37$ $[-8.41,-8.32]$ on all 64 sequences ($-8.26$ on web text and $-8.48$ on chat). The largest single contribution, $-3.68$ or 44\%, comes from the ballast's own block of $\bar v$, and it is the largest in each of the 64 sequences. For the read gate network, we evaluate each sublayer's leading term $W_u\phi(W_d\bar v/n)$ with the ballast's block of $\bar v$ set to zero. Averaged over channels and window sublayers on the same 64 sequences, this raises the ballast's read logit by 2.65 and lowers that of stream~0 by 4.34. The defaults of Proposition~\ref{prop:base} can also be observed directly. We remove all four constants without propagating the change to later sublayers. Over all 64 sequences the mean write scalars are then 1.02 to 1.14 and the mean read gates are 0.38 to 0.57. With only the ballast's constant removed, its write scalar moves from 0.022 to 0.32, with its read gate rising from 0.25 to 0.54. The ballast's constant thus helps keep the ballast itself rarely written and rarely read.

\paragraph{A shift that the two networks cannot see.} We next test whether shifting the ballast affects the model mainly through the two networks rather than the block input. At each sublayer in the window, we add a fixed vector to the ballast, scaled to match the norm of its constant (Fig.~\ref{fig:causal}a). We draw this vector from the null space, from the row space, or at random, with both subspaces defined by the linear maps that the two networks apply to the ballast. On the 16 held-out web documents, a shift in the null space costs +0.058 to +0.064 nats over four draws (mean +0.06), and a shift in the row space costs +0.25 to +0.41 nats (mean +0.33). Since the combined row space of the two networks has dimension at most 324 out of 2{,}560, a random shift lies mostly in the null space and costs +0.07 nats in one draw. Adding a vector of that norm raises the stream's norm on average, so normalization scales down the rest of the stream by a factor of about 0.79. As a control with no shift, scaling the normalized stream by 0.75 costs +0.058 nats, and scaling it by 0.71 costs +0.091 nats (both plotted in Fig.~\ref{fig:causal}a). Both controls shrink the stream more than this factor, so they bound the cost of shrinkage alone from above. The cost of a shift in the null space is thus comparable to that of normalization shrinkage alone, but a shift visible to the two networks costs on average more than five times as much.

The account so far rests on one model. We next ask how much of it holds in other models.

\subsection{Other Multi-Stream Models}
\label{sec:public}

We repeat the analysis on eight public checkpoints with four streams each. Six are Hyper-Connection (HC) or mHC models of about 400M parameters with 16, 42 and 70 layers \citep{depthbench}. The other two are a reproduction \citep{m781hf} of the mHC-781M model of \citet{peng} and a third-party mHC-3B model \citep{mhc3bhf}. Their \emph{connectors}, which compute the weights for reading, writing and mixing, have static terms of their own. In HC a weight is a static term plus a tanh of a linear function of the state \citep{zhu}. In mHC the static term sits inside a sigmoid \citep{xie}. Even so, removing all four constants costs at least 5.06 nats in each of them (Table~\ref{tab:share}).

How well a fixed vector replaces the constant depends on how the constant enters a reader. Its coefficient must vary little over tokens, and a bias added after a nonlinearity cannot reproduce a constant that enters before it (Proposition~\ref{prop:fold}, Appendix~\ref{app:public}, Fig.~\ref{fig:public}). The pattern of Qwen3.8-Flash-Next is less general. The least-read stream is the most costly to stop reading in only 2 of the 8 models. The most-read stream is the most costly in 3 of the 8, so in these models the read weight does not indicate which stream the blocks depend on most. In 5 of the 8, the most costly stream is the one whose constant supplies the largest share of the block input (column Const.\ of Table~\ref{tab:public-streams}). What carries over is a more general conclusion that a low read weight does not mean the constant of a stream can be dropped. Removing the constant of the least-read stream costs 1.98 to 18.59 nats in every model (Table~\ref{tab:public-streams}). A read weight records how much of a stream enters the block, not how much the model relies on what the stream holds.

We also ask whether these models keep their bias in one stream (Table~\ref{tab:share}, Appendix~\ref{app:public}). In the six models of \citet{depthbench}, keeping the constant of a single stream and removing the other three recovers at most 37\% of the cost of removing all four, so no single stream holds enough of the bias. In these models the four constants also point in similar directions, with pairwise cosines of 0.63 to 1.00 and at least 0.84 in four of the six. By contrast, in the other two public models, keeping the constant of the least-read stream alone recovers 90\% (781M) and 77\% (3B), as in Qwen3.8-Flash-Next. In the 3B model, not reading this stream costs only 0.60 nats, since not reading acts at the block input alone. Removing its constant costs 4.56 nats, and removing it from the connector alone already costs 4.03 (Table~\ref{tab:public-streams}).

\paragraph{A second production model.} The eight checkpoints above are small. Raon-1 mini \citep{raon} is a public mixture-of-experts model with 28.8B parameters, 25 layers and four streams. Its connector uses one scalar read weight and one scalar write weight per stream, both carrying static biases. We apply the interventions of Section~\ref{sec:setup} in a window fixed in advance, sublayers 4 to 43 of 50 (Appendix~\ref{app:public}). Over this window, stream 2 has the lowest mean read weight at 0.13, compared with 0.30, 0.24 and 0.34 for the other streams. As in Qwen3.8-Flash-Next, this stream is populated at the very start of the network. The first sublayer supplies 95\% of its constant at window entry. Not reading stream 2 costs 1.72 nats against at most 1.20 for any other stream, though four later sublayers that read it heavily account for 1.43 nats (Appendix~\ref{app:public}). Removing its constant costs 10.68 nats, which is 90\% of the cost of removing all four and far above the 4.78 of the next stream. Hiding that constant from the connector alone already costs 5.96 nats. Zeroing every static bias of the connector over the same window costs only 0.40 nats, about 15 times less. This mirrors our small models at the default learning rate, where the gate and write biases stay far smaller than the constant terms they would replace (Section~\ref{sec:early}). Over the whole window, keeping only stream 2's constant recovers 16\% of the cost of removing all four constants, whereas no other stream recovers more than 1\%. The constant of stream 2 is thus necessary over the whole window but not sufficient. Concentration is much stronger in sublayers 4 to 27 (a split chosen after seeing the read weights of the first run, Appendix~\ref{app:public}). There, the blocks read stream 2 with a mean weight of 0.018, so not reading it costs 0.14 nats. Removing its constant there still costs 10.23 nats, and keeping only its constant recovers 76\% of the cost of removing all four. Unlike in Qwen3.8-Flash-Next, a fixed vector is a less exact substitute, leaving 0.70 nats at the connector over the full window (Appendix~\ref{app:public}).

\paragraph{Summary.} In every model tested, hiding a stream constant from some reader is costly. A fixed term recovers most of that cost only where it enters on the same side of any nonlinearity as the constant and the constant's coefficient varies little over tokens (Proposition~\ref{prop:fold}). When all four constants are folded at both readers in the eight public models, 10 to 68\% of the removal cost remains (Table~\ref{tab:share}). Across architectures, a low read weight therefore gives no guarantee that a stream's constant can be dropped. Where the bias sits differs across models. In Qwen3.8-Flash-Next, in the 781M and 3B models, as well as in sublayers 4 to 27 of Raon-1 mini, the least-read stream holds most of the bias. In the six models of \citet{depthbench}, it is spread across all four streams. The stronger pattern, in which the least-read stream is also the most costly to stop reading, holds in Qwen3.8-Flash-Next and in 2 of the 8 public checkpoints. In Raon-1 mini it holds on the window average only, driven by four sublayers that read the stream heavily (Appendix~\ref{app:public}).

\section{Two Tests of the Account}
\label{sec:exp}

Section~\ref{sec:analysis} leads to two tests. A stream used as a bias has to be read by the two networks but need not be written often, so most writes into it should be small and safe to skip (Section~\ref{sec:wthr}). If stream constants stand in for biases that are missing or too small, a model whose explicit bias terms grow larger should rely less on those constants without raising held-out loss (Section~\ref{sec:early}).

\subsection{Skipping Small Writes at Inference}\label{sec:wthr}

\begin{figure*}[t]\centering\includegraphics[width=0.96\textwidth]{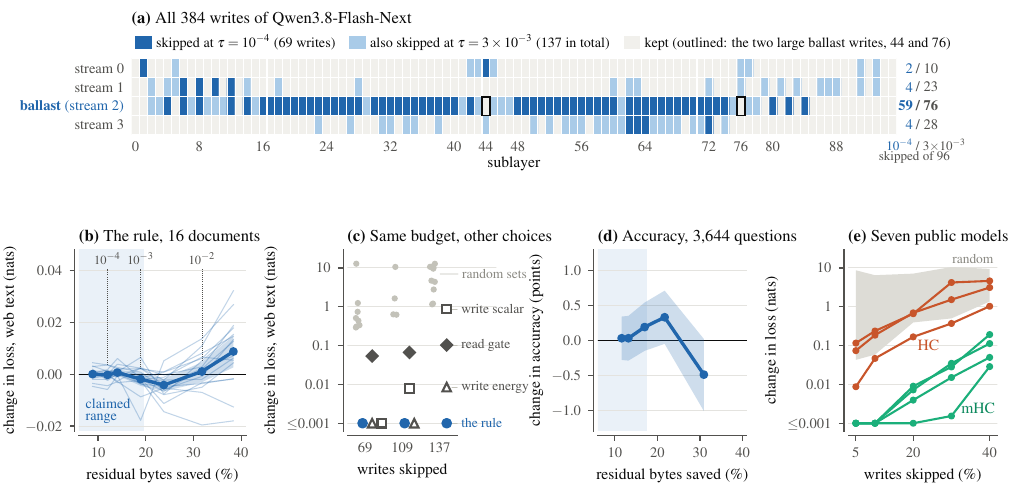}
\caption{\textbf{The write-size rule selects mostly writes into the ballast.} (a) Every write of Qwen3.8-Flash-Next, colored by the threshold at which the rule skips it, with the counts per stream at the two thresholds on the right. (b) Change in loss against residual bytes saved. Each point is one threshold, from $\tau=3\times10^{-5}$ to $3\times10^{-2}$ in half-decade steps, and three of them are labeled above the curve. Thin lines are the 16 held-out web documents, and the band is the 95\% paired bootstrap interval. (c) The same budgets (69, 109 or 137 writes, corresponding to 12\%, 19\% or 24\% of residual bytes) filled by three other scores or at random (gray dots). Each score is labeled at its point for 137 writes. Changes at or below 0.001 nats, negative ones included, sit on the floor. (d) Change in accuracy on 3{,}644 questions against the original model of the same run, with a 95\% interval. Shading in (b) and (d) marks the range we claim, $\tau\le10^{-3}$. (e) Seven of the eight public models (mHC-3B in Table~\ref{tab:public}), where a skipped write saves no traffic. Curves show the loss when the 5 to 40\% of writes with the lowest relative energy are skipped, alongside the range of two random sets of the same size in every model (gray).}\label{fig:traffic}\end{figure*}

Our account makes an asymmetric prediction. A stream that serves as a bias must be read, but it need not be written often. Inside the window, not reading the ballast at the block input costs 5.34 nats on web text, and hiding its constant from the two networks costs 5.88. By contrast, skipping 59 of its 96 writes across the model, together with 10 writes into other streams, costs nothing measurable.

\paragraph{The write-size rule.} On calibration tokens, in one unmodified forward pass, we compute the relative write energy of Eq.~\eqref{eq:e} for every write. Given a threshold $\tau$, the set of writes with relative energy below $\tau$ is fixed once, and at inference every write in this set is skipped. The rule covers all 96 sublayers (384 writes) and is not restricted to the analysis window. The set does not depend on the token, and nothing is retrained.

\paragraph{Selected writes.} Fig.~\ref{fig:traffic}a shows all 384 writes. The median relative energy is $3.5\times10^{-5}$ for the ballast and 0.011 to 0.106 for the other streams. The rule knows nothing about the roles of the streams. At $\tau=10^{-4}$ it skips 69 writes, 59 of them into the ballast. At $\tau=3\times10^{-3}$ it skips 137, with 76 into the ballast and 61 elsewhere.

\paragraph{Main results.} For $10^{-4}\le\tau\le10^{-3}$ the rule skips 69 to 109 of the 384 writes (18 to 28\%, or 12 to 19\% of residual bytes), and the loss does not rise measurably (Fig.~\ref{fig:traffic}b). On the split of Table~\ref{tab:wthr} every likelihood interval contains zero, and on three other splits the loss falls slightly (Appendix~\ref{app:wthr}). At $\tau=10^{-3}$, \dn{} is $-0.0019$ $[-0.0045,+0.0005]$ on web text, and accuracy, measured with a separate calibration sample, changes by $+0.19$ $[-0.15,+0.54]$ points (Fig.~\ref{fig:traffic}d). Random choices are far worse. Ten random sets of 137 writes cost 1.15 to 12.8 nats on web text. At $\tau=3\times10^{-3}$ the loss falls on both domains, by 0.0042 and 0.0029 nats, with intervals that exclude zero. Only 4 of the 28 writes this threshold adds go into the ballast, so we claim the rule only for $\tau\le10^{-3}$ (Table~\ref{tab:wthr}, Appendix~\ref{app:eval}). %

\paragraph{Comparison with other rankings.}\looseness=-1 We rank the same 384 writes by three other scores from the same calibration pass and skip the lowest 69, 109 or 137 (Fig.~\ref{fig:traffic}c, Table~\ref{tab:rank}). (i) Ranking each write by the mean read gate of its stream at that sublayer raises the loss at every budget, by 0.054, 0.067 and 0.10 nats on web text. (ii) The mean squared write scalar is harmless at 69 writes, whereas it costs 0.008 nats at 109 and 0.87 nats at 137. (iii) The unnormalized write energy is as harmless as the rule up to 109 writes and costs 0.0085 nats at 137. A small write scalar alone is not enough. A write can be skipped when it is small relative to the stream it enters, which is what Eq.~\eqref{eq:e} measures. The read gate of the receiving stream does not identify such writes.

\paragraph{Public models.} Across the eight public checkpoints, the rule is harmless for the lowest 10\% of writes in the five mHC models (at most 0.0005 nats). It fails in the HC models, where the smallest 5\% already cost $+0.009$ to $+0.116$ nats (Fig.~\ref{fig:traffic}e for seven of them, Table~\ref{tab:public} for all eight). In these two families a skipped write saves no traffic, since the mixing matrix still rewrites every stream.

\subsection{Explicit Biases in Place of Stream Constants}
\label{sec:early}

Massive activations disappear when attention is given explicit bias terms \citep{sun}. We ask whether stream constants behave in the same way. We measure reliance by removing the constants of all four streams inside the analysis window, since the bias can be spread over several streams (Section~\ref{sec:bias}).

\paragraph{Setup.} We train Gated Residual models with 12 layers, $d=512$ and about 100M parameters on a SlimPajama subset \citep{slimpajama}, with softmax attention only, for 21{,}000 steps of $64\times1024$ tokens (Appendix~\ref{app:scratch}). The models are trained with Muon on their hidden matrices and AdamW on the remaining parameters. Models with biases have bias terms in the two networks and at the block input. A seed fixes both the initialization and the data order, so models with the same seed are paired. Retraining a seed moves held-out loss by at most 0.0045, so we read nothing into differences below 0.005. The interventions of Section~\ref{sec:analysis} act on the middle two thirds of the sublayers, which are sublayers 4 to 19 in a 12-layer model. Models with 24 layers follow the same setup with about 148M parameters, using sublayers 8 to 39 as their window (Appendix~\ref{app:scratch}).

\begin{table*}[t]
\caption{\textbf{Raising the bias learning rate lowers held-out loss and weakens stream constants.} Bias LR is the multiplier on the learning rate of the bias terms. Loss is the held-out loss of each seed, with the mean in the next column. Removed is \dn{} when the constants of all four streams are removed inside the analysis window, as a range over seeds. Share is the largest share of the energy of a stream that its constant holds, averaged over the sublayers of the window. The row without bias for the 12-layer models uses the eight seeds of Table~\ref{tab:runs} and is not paired by seed with the other rows. The rows for the 24-layer models share the same three seeds, and the row without bias there comes from reruns. The last two 12-layer rows replace the fourth stream by one that only the first four sublayers write, or by a learned fixed vector that no sublayer writes. The share of the fixed-vector stream is 1 by construction. The last row is Qwen3.8-Flash-Next on web text (Table~\ref{tab:joint}), with the share of the ballast.}
\label{tab:biaslr}
\begin{center}
\begin{small}
\begin{tabular}{@{}llclccc@{}}
\toprule
Layers & Biases & Bias LR & Loss (seeds) & Mean & Removed & Share\\
\midrule
12 & no & & 2.8458 to 2.8735 & 2.8570 & +2.92 to +3.38 & 0.22 to 0.36\\
12 & yes & 1 & 2.8563, 2.8560, 2.8554 & 2.8559 & +1.66 to +2.12 & 0.14 to 0.19\\
12 & yes & 10 & 2.8291, 2.8295, 2.8324 & 2.8303 & +1.05 to +1.17 & 0.07 to 0.08\\
12 & yes & 100 & 2.8184, 2.8324, 2.8317 & 2.8275 & +0.57 to +0.62 & 0.05\\
12 & yes, normalization LR 100 & 1 & 2.8638, 2.8627, 2.8661 & 2.8642 & +4.22 to +5.01 & 0.13 to 0.17\\
12 & yes, reserved stream ($k=4$) & 1 & 2.8358, 2.8410, 2.8388 & 2.8385 & +1.58 to +1.89 & 0.20 to 0.22\\
12 & yes, fixed-vector stream & 1 & 2.8353, 2.8445, 2.8320 & 2.8373 & +2.09 to +2.79 & 1.00\\
24 & no & & 2.7487, 2.7710, 2.7769 & 2.7655 & +2.41 to +3.27 & 0.19 to 0.25\\
24 & yes & 1 & 2.7517, 2.7653, 2.7599 & 2.7590 & +1.29 to +1.78 & 0.14 to 0.24\\
24 & yes & 10 & 2.7289, 2.7457, 2.7417 & 2.7388 & +1.12 to +2.33 & 0.07 to 0.08\\
24 & yes & 100 & 2.7368, 2.7374, 2.7458 & 2.7400 & +0.42 to +0.47 & 0.04\\
\midrule
Qwen3.8-Flash-Next & no & & & & +9.88 & 0.62\\
\bottomrule
\end{tabular}
\end{small}
\end{center}
\end{table*}

\paragraph{A single stream also carries a constant.} A Transformer with one residual stream, trained in the same way, already relies on a constant. In four checkpoints, three with 12 layers and one with 48, the mean over tokens holds 45 to 54\% of the energy of the stream. Removing it costs 5.26 to 6.32 nats, and a fixed vector in its place costs 0.03 to 0.07 nats. These baselines have no bias at the block input (Appendix~\ref{app:scratch}). Reliance on a constant is therefore not specific to multiple streams. What multiple streams add is a second kind of reader. The gate and write networks read the constant directly, even when it sits in a stream that the blocks barely read.

\paragraph{Biases at the default learning rate change little.} We add bias terms to the two networks and to the block input. Held-out loss is 2.8559 with these biases and 2.8570 without (Table~\ref{tab:biaslr}). Removing all constants costs 1.66 to 2.12 nats with biases and 2.92 to 3.38 nats without. The reliance weakens but stays large. The learned biases of the two networks stay far smaller than the constant terms they would have to replace. Module by module, we compare the norm of each bias term against that of the constant term added in the same place by a fixed-vector stream with a fixed read gate (Table~\ref{tab:biassize}, Appendix~\ref{app:scratch}). The median ratio is 0.034 for the gate network and 0.037 for the write network, compared with 0.955 at the block input.

\paragraph{A higher bias learning rate lowers loss and reliance.} We then raise the learning rate of the bias terms alone. At 10 times the default rate, held-out loss falls in all three seeds, by 0.0272, 0.0265 and 0.0230 nats. The cost of removing all constants falls to 1.05 to 1.17 nats. The learned biases grow alongside this drop, with their median ratio to the fixed-vector constant term rising to 0.32 for the gate network and 0.51 for the write network. At 100 times the default rate, the mean loss is 2.8275, nearly unchanged from 2.8303 at 10 times (Table~\ref{tab:biaslr}). The cost of removing all constants keeps falling, to about a fifth of the cost without bias. At this rate the median bias ratios reach 1.57 and 1.36, so in the median module both biases exceed the constant terms of the fixed-vector stream, yet removing all constants still costs 0.57 to 0.62 nats. Larger biases thus reduce the reliance without ending it. The gain is specific to the bias terms. Raising the learning rate of the normalization weights by 100 times instead raises the loss by 0.007 to 0.011 nats. It also raises the cost of removing all constants, which reaches 4.22 to 5.01 nats. In the 24-layer models the loss gain holds at both rates, and the cost of removing all constants falls at the hundredfold rate only. A rate 100 times the default lowers the loss in all three seeds, by 0.0149, 0.0279 and 0.0141 nats. The cost of removing all constants falls from at least 1.29 nats to at most 0.47. Across the three seeds, the median bias norm over modules rises 57 to 62 times for the gate network and 39 to 44 times for the write network (Appendix~\ref{app:scratch}). At 10 times the default rate, the loss also falls in all three seeds, by 0.0228, 0.0196 and 0.0182 nats, and the largest constant share falls by 41 to 65\% (Table~\ref{tab:biaslr}). The cost of removing all constants does not fall at this rate. It is 1.12 to 2.33 nats, overlapping the 1.29 to 1.78 at the default rate.

\paragraph{A stream can supply the same bias.} Providing a steady stream directly lowers loss even at the default bias learning rate. Reserving the last of four streams so that only the first four sublayers write to it lowers mean held-out loss from 2.8559 to 2.8385 across three seeds (Table~\ref{tab:biaslr}). In these models the reserved stream is read least, with a mean gate of 0.30 to 0.31 against 0.39 to 0.58 for the other streams, and not reading it costs the least, 0.10 to 0.13 nats. Its constant is still the most costly to remove, at 0.40 to 0.57 nats, and keeping it alone recovers 54 to 65\% of the cost of removing all four. That cost is 1.58 to 1.89 nats, close to the 1.66 to 2.12 of the models without a reserved stream. Reserving a stream thus moves the bias into that stream and does not reduce the reliance on constants. Replacing the reserved stream with a learned fixed vector that no sublayer writes reaches 2.8373, lower than four free streams by 0.0210, 0.0115 and 0.0234 nats across the three seeds. Removing all four constants then costs 2.09 to 2.79 nats, of which the fixed-vector stream itself accounts for 1.56 to 2.27 nats. A stream with no token content thus matches the gain of a reserved stream. Biases trained at 10 times the default rate reach a lower mean loss of 2.8303 without any dedicated stream, beating the fixed-vector stream in two of three seeds (Table~\ref{tab:biaslr}). Appendix~\ref{app:scratch} reports further variations, including the choice of how many sublayers write the reserved stream, a two-stream control, value residual learning and a pair of 48-layer models.

\paragraph{A rarely written stream remains.} Larger biases do not prevent a rarely written stream from forming. In all six models trained at 100 times the default rate, three at each depth, the least-written stream has a mean write scalar of 0.04 to 0.08. Its constant is barely used. Removing it costs 0.006 to 0.011 nats, the smallest cost of the four streams in every model. The bias has also moved to other streams. In the models without bias, the stream with the largest energy at window entry is also the stream whose constant recovers the most when kept alone. This holds in 10 of 11 models, eight with 12 layers and three with 24. In the six models trained at 100 times the default rate, these two streams differ in every case. The ballast of Qwen3.8-Flash-Next thus combines two things that can be separated. One is a stream that is rarely written. The other is the bias that this stream carries.

\raggedbottom %
\paragraph{What the test shows.} A token-independent term that is trained to an adequate size lowers the mean loss by 0.017 to 0.028 nats in these models, whether it sits in explicit bias terms or in a steady stream. Reliance on stream constants also responds to the biases, but not in step with the loss. In the 12-layer models a tenfold rate lowers both. In the 24-layer models the loss falls at a tenfold rate, while the cost of removing all constants falls only at a hundredfold rate. When a steady stream is supplied instead, the bias moves into that stream. The multiplier also scales the block-input bias, so this test does not separate the two networks from the block input. Qwen3.8-Flash-Next, whose two networks have no bias terms at all, is the case in which the bias has to come from the streams.

\section{Limitations}
\label{sec:limits}

Our findings on production Gated Residual models come from one checkpoint, Qwen3.8-Flash-Next. In the nine other models we tested, the reliance on stream constants holds, but the least-read stream is the most costly to stop reading in only some of them (Section~\ref{sec:public}), and in none of the from-scratch models of Table~\ref{tab:runs} in which we measured the cost per stream. The link between small bias terms and this reliance is tested by intervention in models of 100M to 150M parameters, and we did not retrain Qwen3.8-Flash-Next with biases. All from-scratch models train their hidden matrices with Muon and their biases with AdamW at one base learning rate, so the small default biases and the gain from a higher bias learning rate may be specific to this pairing. In the 24-layer models a tenfold rate lowers the loss without lowering the cost of removing all constants, and the bias multiplier does not separate the gate and write biases from the block-input bias. A fixed vector restores 94\% of the accuracy that removing the constant destroys, so the constant is mostly but not only a bias. We use the write-size rule as a test of the account and not as a speedup. We claim it for $\tau\le10^{-3}$, a range fixed after seeing the held-out results.

\section{Conclusion}

We asked what the least-read stream of a production Gated Residual model carries and why it cannot be dropped. Two findings answer this. The blocks depend on what this stream passes through its small read gate, so not reading it costs more than not reading any other stream. The read gate also governs only one of three readers. The gate and write networks read every stream directly without bias terms and take the largest share of their bias from a token-independent vector that this stream holds. A small read gate therefore does not show that a stream can be dropped.

The reliance on stream constants is not specific to this model. It appears in eight public HC and mHC checkpoints, as well as in a second production model, Raon-1 mini, although their connectors have static terms of their own. Two experiments support the account. In Qwen3.8-Flash-Next, writes that are small relative to their stream can be skipped at no measurable cost, where a ranking by read gate fails. In models trained from scratch, the bias moves between explicit bias terms and streams. In the 12-layer models, a tenfold learning rate on the bias terms enlarges them, cuts reliance on stream constants and lowers held-out loss by 0.026 nats, whereas reserving a stream moves the bias into it. In the 24-layer models, the tenfold rate lowers the loss, and reliance falls only at the hundredfold rate.

Two practical points follow. First, the bias terms of a Gated Residual may need a higher learning rate than the default. These terms add about 0.1\% to the parameters of our models. Whether this holds at production scale is the main open question. Second, a stream should be judged by removing its constant and its token part separately for each reader, rather than by its read gate. A read gate shows how much of a stream enters a block, but it does not show what the gate and write networks take from that stream.

\flushbottom
\section*{Impact Statement}
This paper studies how multi-stream language models use their residual state. Its findings concern how read gates should be interpreted and what role bias terms play in such architectures, and they may inform how these models are analyzed, pruned and trained. We see no societal consequences specific to this work beyond those of language-model research in general.

\section*{AI Disclosure Statement}
Large language models assisted with code, literature search and drafting, and the authors take full responsibility for the content.

\setlength{\bibsep}{2pt plus 1pt} %
\bibliography{refs}
\bibliographystyle{icml2026}                 %

\newpage
\appendix
\onecolumn

\section{Stream Ablations}
\label{app:ablate}

\begin{table}[ht]
\caption{Damage from taking a stream away in the window, \dn{} web / chat, 64 sequences. The number after each stream is its mean read gate in the window.}
\label{tab:ablate}
\begin{center}
\begin{small}
\begin{tabular}{@{}lcccc@{}}
\toprule
Stream (gate) & Not read & Mean ablation & Resample & Constant removed\\
\midrule
2 (0.25) & +5.34 / +6.45 & +1.69 / +1.33 & +4.56 / +4.19 & +4.09 / +6.05\\
3 (0.58) & +1.03 / +0.38 & +1.62 / +0.70 & +1.77 / +1.33 & +0.09 / +0.01\\
0 (0.69) & +0.86 / +0.49 & +1.46 / +0.99 & +1.05 / +0.74 & +0.53 / +0.09\\
1 (0.51) & +0.28 / +0.12 & +0.70 / +0.36 & +0.29 / +0.17 & +0.17 / +0.03\\
\bottomrule
\end{tabular}
\end{small}
\end{center}
\end{table}

In Table~\ref{tab:ablate}, not reading, resampling the token part and removing the constant all rank stream~2 first by a wide margin. A mean ablation keeps each stream's constant, and under it streams 2 and 3 tie (95\% intervals on web text $[1.60,1.79]$ and $[1.53,1.74]$).

\paragraph{Folding.} Folding replaces what a reader takes from the constant by a fixed quantity computed on the calibration sequences. The gate and write networks see the calibration mean of the normalized stream $\hat R_i$ in place of the stream. At the block input, the constant enters through the term $G_i\odot\gamma_i\odot m_i/(n\,\mathrm{rms}(R_i))$, where $\gamma_i$ is the gain of the norm. This term varies with the token through the gate and the norm, and folding replaces it by its mean over calibration tokens. The token part still reaches the block input.

\paragraph{Removing the constant reader by reader.} In a separate run we let one kind of reader at a time see the ballast without its constant, inside the window, while the other readers see it unchanged (\dn{} web / chat on all 64 sequences, 95\% interval for web text). Removing it costs $+4.03$ / $+5.99$ for all readers (Table~\ref{tab:joint}), $+6.10$ / $+5.62$ $[+5.89,+6.35]$ for the gate networks only, $+2.94$ / $+4.81$ $[+2.79,+3.10]$ for the write networks only, $+5.88$ / $+8.11$ $[+5.73,+6.04]$ for the gate and write networks, and $+0.98$ / $+0.36$ $[+0.81,+1.18]$ for the block input only. We add two controls. The whole stream set to zero for all readers costs $+8.87$ / $+9.57$ $[+8.71,+9.06]$. Replacing the constant by a random vector of the same norm orthogonal to it, with the token part unchanged, costs $+4.67$ / $+6.24$ $[+4.48,+4.87]$. Removing the constant thus does less damage than zeroing the whole stream, and its cost is not an effect of the change in norm, since the orthogonal vector costs slightly more than removal, with intervals that do not overlap. The costs are not additive. Readers that disagree about the stream can do more harm than readers that all miss its constant, as the gate networks alone show on web text and the two networks together show on both. The single-reader arms should not be compared in size. For the gate and write networks the constant is subtracted before normalization, which then amplifies what is left of the stream. At the block input the constant's term is subtracted after normalization, so nothing is amplified.

\paragraph{Replacing the token part by token ID.} For each sublayer inside the window, we compute the mean token part of the ballast for every token ID on the 32 calibration sequences. On the 32 held-out sequences, replacing the token part at each position with the mean for its token ID costs +0.25 / +0.08 nats. Token IDs absent from the calibration sequences are mapped to the zero vector, which discards their token part. Across the held-out sequences, 86\% of tokens have IDs present in the calibration set, while the remaining 14\% have their token part discarded, making the held-out cost conservative. Token IDs appearing only once in the calibration sequences account for 4.1\% of held-out tokens. Scoring the 32 calibration sequences themselves, on which the means were computed, lowers the cost to +0.04 / +0.05 nats. On the held-out sequences and averaged over the window, these token ID means explain 40\% of the variance of the token part.

\paragraph{Removing several constants at once.} Table~\ref{tab:joint} comes from one separate run with the configuration of run B of Table~\ref{tab:readers}. The constants of the listed streams are subtracted before normalization, for every reader, in every sublayer of the window. The single-stream values reproduce run B, and those of streams 0, 1 and 3 match Table~\ref{tab:ablate}. The cosines between the constants of the four streams are means over the sublayers of the window, computed from the stream means stored in one recorded run. Between streams 0, 1 and 3 they are 0.44 to 0.58, and between the ballast and these three they are $-0.44$ to $-0.23$. The ballast's constant also has the largest norm, 1.85 against 0.94 to 1.43.

\begin{table}[ht]
\caption{Removing the constants of several streams of Qwen3.8-Flash-Next at once, and fixed vectors for the two networks. \dn{} web / chat inside the window, 64 sequences, 95\% interval for web text. Held-out: the 32 held-out sequences.}
\label{tab:joint}
\begin{center}
\begin{small}
\begin{tabular}{@{}lccc@{}}
\toprule
 & \begin{tabular}[c]{@{}c@{}}\dn{}\\(web / chat)\end{tabular} & Web interval & Held-out\\
\midrule
Constant of stream 0 removed & +0.53 / +0.09 & $[+0.49,+0.59]$ & +0.53 / +0.10\\
Constant of stream 1 removed & +0.17 / +0.03 & $[+0.14,+0.21]$ & +0.16 / +0.03\\
Constant of stream 3 removed & +0.09 / +0.01 & $[+0.08,+0.10]$ & +0.08 / +0.01\\
\quad sum of the three & +0.79 / +0.13 & & \\
Constants of streams 0, 1, 3 removed together & \textbf{+2.98 / +1.09} & $[+2.85,+3.13]$ & +2.96 / +1.08\\
Constant of stream 2 (ballast) removed & +4.03 / +5.99 & $[+3.83,+4.27]$ & +4.00 / +5.88\\
All four constants removed & \textbf{+9.88 / +10.95} & $[+9.63,+10.15]$ & +10.06 / +10.90\\
\midrule
Two networks: fixed vector for the ballast & +0.02 / +0.02 & $[+0.02,+0.03]$ & +0.02 / +0.02\\
Two networks: fixed vectors for all four streams & +0.56 / +0.12 & $[+0.47,+0.68]$ & +0.56 / +0.12\\
\bottomrule
\end{tabular}
\end{small}
\end{center}
\end{table}

\section{The Write-Size Rule in Qwen3.8-Flash-Next}
\label{app:wthr}

\begin{table}[ht]
\caption{Skipping writes in Qwen3.8-Flash-Next. \dn{} is in nats per token on 16 held-out web and 16 held-out chat sequences (32{,}752 and 30{,}618 scored tokens, with base losses of 1.8316 and 0.2293). Brackets are 95\% paired bootstrap intervals over sequences. $\Delta$acc is the change in accuracy on 3{,}644 multiple-choice questions against the original model in the same run, in points, with a 95\% interval. The accuracy runs calibrate on a different text sample and skip slightly fewer writes, given in parentheses. Bold marks the range we claim, $\tau\le10^{-3}$.}
\label{tab:wthr}
\begin{center}
\begin{small}
\setlength{\tabcolsep}{4pt}
\resizebox{\linewidth}{!}{%
\begin{tabular}{@{}lrrlll@{}}
\toprule
Rule & Writes skipped & Residual bytes saved & \dn{} web & \dn{} chat & $\Delta$acc (points) \\
 & (into ballast) & (\%) & & & (writes skipped) \\
\midrule
\textbf{Threshold} $\boldsymbol{\tau=3\!\times\!10^{-5}}$ & 51 (46) & 8.9 & $+0.0000$ [$-0.0011$, $+0.0012$] & $+0.0001$ [$-0.0002$, $+0.0004$] & -- \\
\textbf{Threshold} $\boldsymbol{\tau=10^{-4}}$ & 69 (59) & 12.0 & $-0.0003$ [$-0.0015$, $+0.0008$] & $+0.0000$ [$-0.0004$, $+0.0004$] & $+0.03$ [$-0.28$, $+0.34$] (67) \\
\textbf{Threshold} $\boldsymbol{\tau=3\!\times\!10^{-4}}$ & 81 (64) & 14.1 & $+0.0006$ [$-0.0005$, $+0.0017$] & $-0.0003$ [$-0.0008$, $+0.0002$] & $+0.03$ [$-0.29$, $+0.35$] (76) \\
\textbf{Threshold} $\boldsymbol{\tau=10^{-3}}$ & 109 (72) & 18.9 & $-0.0019$ [$-0.0045$, $+0.0005$] & $-0.0002$ [$-0.0006$, $+0.0003$] & $+0.19$ [$-0.15$, $+0.54$] (98) \\
Threshold $\tau=3\!\times\!10^{-3}$ & 137 (76) & 23.8 & $-0.0042$ [$-0.0066$, $-0.0018$] & $-0.0029$ [$-0.0036$, $-0.0022$] & $+0.33$ [$-0.05$, $+0.71$] (125) \\
Threshold $\tau=10^{-2}$ & 183 (80) & 31.8 & $+0.0010$ [$-0.0031$, $+0.0046$] & $-0.0021$ [$-0.0033$, $-0.0009$] & $-0.49$ [$-1.01$, $+0.02$] (178) \\
Threshold $\tau=3\!\times\!10^{-2}$ & 221 (82) & 38.4 & $+0.0087$ [$+0.0026$, $+0.0147$] & $-0.0010$ [$-0.0027$, $+0.0008$] & -- \\
\midrule
Random, 137 writes, draw 1 & 137 & 23.8 & $+10.04$ [$+9.75$, $+10.35$] & $+10.93$ [$+10.76$, $+11.10$] & -- \\
Random, 137 writes, draw 2 & 137 & 23.8 & $+1.15$ [$+1.04$, $+1.27$] & $+0.48$ [$+0.43$, $+0.52$] & -- \\
\bottomrule
\end{tabular}}
\end{small}
\end{center}
\end{table}

\begin{table}[ht]
\caption{Other ways to choose the writes at equal budget, on the held-out sequences of Table~\ref{tab:wthr}. All scores come from one calibration pass, in which $e$ is the relative write energy (the rule), $\overline{s^2}$ the mean squared write scalar, $e^{\mathrm{raw}}$ the unnormalized write energy and $\bar g$ the mean read gate of the stream at that sublayer. The writes with the lowest 69, 109 or 137 scores are skipped. Ballast: writes into the ballast. Shared: writes also chosen by the rule. The rows for $e$ are those of Table~\ref{tab:wthr}.}
\label{tab:rank}
\begin{center}
\begin{small}
\begin{tabular}{@{}llllrr@{}}
\toprule
Writes skipped & Score & \dn{} web & \dn{} chat & Ballast & Shared\\
\midrule
69 & $e$ (the rule) & $-0.0003$ [$-0.0015$, $+0.0008$] & $+0.0000$ [$-0.0004$, $+0.0004$] & 59 & 69\\
69 & $\overline{s^2}$ & $-0.0001$ [$-0.0022$, $+0.0019$] & $-0.0001$ [$-0.0005$, $+0.0004$] & 48 & 56\\
69 & $e^{\mathrm{raw}}$ & $-0.0001$ [$-0.0017$, $+0.0015$] & $-0.0002$ [$-0.0006$, $+0.0002$] & 58 & 65\\
69 & $\bar g$ & $+0.0537$ [$+0.0404$, $+0.0687$] & $+0.0042$ [$+0.0016$, $+0.0069$] & 29 & 29\\
\midrule
109 & $e$ (the rule) & $-0.0019$ [$-0.0045$, $+0.0005$] & $-0.0002$ [$-0.0006$, $+0.0003$] & 72 & 109\\
109 & $\overline{s^2}$ & $+0.0079$ [$+0.0031$, $+0.0120$] & $-0.0013$ [$-0.0025$, $-0.0001$] & 64 & 82\\
109 & $e^{\mathrm{raw}}$ & $-0.0017$ [$-0.0051$, $+0.0014$] & $-0.0007$ [$-0.0015$, $-0.0000$] & 71 & 90\\
109 & $\bar g$ & $+0.0665$ [$+0.0531$, $+0.0817$] & $+0.0044$ [$+0.0015$, $+0.0074$] & 54 & 62\\
\midrule
137 & $e$ (the rule) & $-0.0042$ [$-0.0066$, $-0.0018$] & $-0.0029$ [$-0.0036$, $-0.0022$] & 76 & 137\\
137 & $\overline{s^2}$ & $+0.8657$ [$+0.7337$, $+0.9967$] & $+0.0459$ [$+0.0350$, $+0.0573$] & 68 & 100\\
137 & $e^{\mathrm{raw}}$ & $+0.0085$ [$+0.0033$, $+0.0138$] & $-0.0009$ [$-0.0022$, $+0.0005$] & 74 & 112\\
137 & $\bar g$ & $+0.1030$ [$+0.0827$, $+0.1266$] & $+0.0229$ [$+0.0168$, $+0.0289$] & 67 & 85\\
\bottomrule
\end{tabular}
\end{small}
\end{center}
\end{table}

\paragraph{Random sets.} Four random sets of 109 writes cost $+0.62$, $+0.64$, $+1.64$ and $+10.61$ nats on web text and $+0.26$, $+0.32$, $+0.84$ and $+10.67$ on chat. Eight random sets of 69 writes cost $+0.29$, $+0.31$, $+0.33$, $+0.44$, $+0.51$, $+0.74$, $+1.24$ and $+12.83$ nats on web text and $+0.09$, $+0.12$, $+0.16$, $+0.17$, $+0.19$, $+0.23$, $+0.45$ and $+12.14$ on chat. Ten random sets of 137 writes cost $+1.15$, $+1.21$, $+2.78$, $+4.38$, $+4.70$, $+9.57$, $+10.04$, $+10.66$, $+10.68$ and $+12.79$ on web text and $+0.48$, $+0.57$, $+1.00$, $+2.77$, $+4.08$, $+10.52$, $+10.63$, $+10.93$, $+11.21$ and $+13.24$ on chat. Every interval excludes zero. The random sets fall evenly on the four streams (10 to 24 writes per stream at 69, 25 to 45 at 137), whereas the rule puts 59 of 69 and 76 of 137 into the ballast.

\paragraph{Other calibration splits.} We repeat the rule with three other splits of the 64 sequences into calibration and held-out halves, each tested on its own held-out half. At $\tau=3\times10^{-3}$, \dn{} is $-0.0077$, $-0.0077$ and $-0.0070$ on web text and $-0.0021$, $-0.0026$ and $-0.0025$ on chat, with every interval below zero. At $\tau=10^{-3}$ it is $-0.0031$ $[-0.0049,-0.0013]$, $-0.0023$ $[-0.0051,+0.0003]$ and $-0.0021$ $[-0.0041,-0.0001]$ on web text, and two of these three intervals lie below zero. On chat it is $-0.0004$, $-0.0006$ and $-0.0004$. The fall at $3\times10^{-3}$ therefore does not depend on the split.

\section{Proofs}
\label{app:proofs}

\begin{proof}[Proof of Proposition~\ref{prop:base}] (i) With $v=0$, $W_dv/n=0$ and $\phi(0)=0$ for SiLU, so the read logit is $W_u0=0$ and $G=\sigma(0)=\tfrac12$. The write logit is $W_w0=0$ and $s=2\sigma(0)=1$. (ii) The write logit $W_wv/n$ is linear in $v$, so its token mean is $W_w\bar v/n$. (iii) Write $a=W_d\bar v/n$ and $\tilde a=W_d\tilde v/n$. By Taylor's theorem with Lagrange remainder, $\phi(a+\tilde a)=\phi(a)+\phi'(a)\odot\tilde a+\tfrac12\phi''(\xi)\odot\tilde a^{2}$ for a coordinatewise intermediate point $\xi$ between $a$ and $a+\tilde a$, with $\lvert\phi''\rvert$ globally bounded for SiLU. Since $\tilde v$ has zero token mean, the first-order term vanishes in expectation, leaving $W_u\phi(a)$ plus a remainder of second order in $\tilde v$.
\end{proof}

\begin{proposition}[Scale and dilution]\label{prop:scale}
Let a stream have a constant share $\rho^2=\|m\|^2/(\|m\|^2+\mathbb{E}\|\tilde R\|^2)$ and neglect token-level variation in its norm. After normalization, the amplitude of the constant under a multiplier $\beta$ is $a(\beta)\propto\beta\rho/\sqrt{\beta^2\rho^2+1-\rho^2}$. Writes that add token-varying energy without renewing the mean lower $\rho$, and hence $a$.
\end{proposition}

\begin{proof} Scale the constant by $\beta$, so the stream is $\beta m+\tilde R$. Its mean squared norm is $\beta^2\|m\|^2+\mathbb{E}\|\tilde R\|^2$, since $\mathbb{E}\,\tilde R=0$ removes the cross term. If the per-token norm is replaced by this mean, the normalized constant has norm $\beta\|m\|/\sqrt{\beta^2\|m\|^2+\mathbb{E}\|\tilde R\|^2}$, which is $\beta\rho/\sqrt{\beta^2\rho^2+1-\rho^2}$ after dividing numerator and denominator by $\sqrt{\|m\|^2+\mathbb{E}\|\tilde R\|^2}$. A write that adds token-varying energy $\epsilon$ and no mean changes $\rho^2$ to $\|m\|^2/(\|m\|^2+\mathbb{E}\|\tilde R\|^2+\epsilon)$, which is smaller.
\end{proof}

\begin{proposition}[Folding]\label{prop:fold}
Let a reader compute $z(t)=Wh(t)$ with $h(t)=\sum_i c_i(t)\,m_i+r(t)$, where $t$ indexes tokens, $m_i$ is the constant of stream $i$, $c_i(t)$ the coefficient it enters with, and $r(t)$ the contribution of the token parts. Replace $\sum_i c_i(t)\,Wm_i$ by its token mean, a fixed bias. (i) If every $c_i$ is constant over tokens, $z$ is unchanged for every token. (ii) Otherwise the mean squared change is $\sum_{i,k}\mathrm{Cov}(c_i,c_k)\,(Wm_i)^{\!\top}Wm_k$. (iii) If the bias is added after a nonlinearity $\psi$ that is strictly convex or strictly concave over the range of $z$, no fixed bias reproduces the constant's effect unless $z$ is the same for every token.
\end{proposition}

\begin{proof} The change in $z(t)$ is $\sum_i\big(c_i(t)-\bar c_i\big)Wm_i$. (i) It vanishes when every $c_i$ is constant. The converse needs the vectors $Wm_i$ to be linearly independent. (ii) Its mean squared norm is $\sum_{i,k}\mathbb{E}\big[(c_i-\bar c_i)(c_k-\bar c_k)\big](Wm_i)^{\!\top}Wm_k$. (iii) For $\Delta\neq0$, where $\Delta$ is the constant's contribution to $z$, $\psi(z_0+\Delta)-\psi(z_0)$ is strictly monotone in $z_0$ on such a range, so it equals a fixed $b$ for every token only if $z_0$ does not vary. The tanh and the sigmoid are strictly concave for positive arguments and strictly convex for negative ones.
\end{proof}

\paragraph{Response to the scale of the constant.} Table~\ref{tab:scale} gives the measurements behind the statements on scale in Section~\ref{sec:bias}. In the first sweep the ballast's constant is multiplied by $\beta$ before normalization, for every reader. In the second, the fixed vector that stands in for the stream at the gate and write networks is multiplied by $\eta$ after normalization. The first is flat between 0.75 and 2 and the second is not, which is the effect of the norm described by Proposition~\ref{prop:scale}. At the window mean $\rho^2=0.62$ the proposition gives $a(\beta)/a(1)=0.68$, 0.88, 1.13 and 1.18 for $\beta=0.5$, 0.75, 1.5 and 2. Measured directly on the reference forward pass over all 64 sequences, without the gain of the norm as in the proposition, the ratios are 0.70 $[0.69,0.71]$, 0.90, 1.09 and 1.13 $[1.12,1.13]$. With the gain, as in Table~\ref{tab:scale}, each ratio changes by at most 0.006. At $\beta=0.25$ the measured ratio (0.34) is below the prediction (0.39), so we use the proposition only for $\beta\ge0.5$. All entries of Table~\ref{tab:scale} are means over the 64 sequences. Their 95\% intervals on web text extend at most 0.27 nats on either side of the mean, and at most 0.01 for $\beta$ between 0.75 and 2.

\begin{table}[ht]
\caption{Scaling the ballast's constant. \dn{} web / chat inside the window. $\beta$: multiplier on the constant before normalization, all readers. $\eta$: multiplier on the fixed vector seen by the gate and write networks, after normalization. Amplitude: root-mean-square of the token mean of the normalized ballast, with the gain of the norm, under the $\beta$ sweep, averaged over the window.}
\label{tab:scale}
\begin{center}
\begin{small}
\begin{tabular}{@{}rccc@{}}
\toprule
Multiplier & $\beta$ (before the norm) & Amplitude & $\eta$ (after the norm)\\
\midrule
\m1 & +10.33 / +11.07 & 1.214 & +12.60 / +13.43\\
0 & +4.03 / +5.99 & 0.159 & +8.74 / +10.78\\
0.25 & +1.57 / +1.89 & 0.421 & +2.84 / +1.91\\
0.5 & +0.35 / +0.16 & 0.881 & +0.67 / +0.24\\
0.75 & +0.01 / +0.00 & 1.139 & +0.05 / +0.03\\
1 & 0 & 1.268 & +0.02 / +0.02\\
1.5 & +0.01 / +0.00 & 1.384 & +0.44 / +0.13\\
2 & +0.05 / +0.03 & 1.433 & +1.30 / +0.92\\
\bottomrule
\end{tabular}
\end{small}
\end{center}
\end{table}

\section{Evaluation Details}
\label{app:eval}

\paragraph{Reading the three highest-gated streams.} This test runs on all 96 sublayers, not only the window. For each token at each sublayer, the block input keeps only the three streams with the highest read gates (averaged over channels), and their sum is still divided by four. On the 3{,}644 questions this lowers accuracy from 88.69\% to 80.60\%, by 8.10 percentage points (95\% interval 6.94 to 9.22 from a bootstrap over questions, with 393 questions lost and 98 gained, McNemar $p<10^{-39}$). The drop is 9.1 points on MMLU and 3.4 on ARC-Challenge. On the held-out sequences the selection costs $+0.28$ / $+0.09$ nats. The selection saves nothing under our count, because the gates must read the whole state before they choose.

\paragraph{Independent checks.} On the public mHC-781M model, an independently written pipeline on a different text sample reproduces the damage from every single-stream intervention with a Spearman correlation of 0.985.

\paragraph{Likelihood.} The 64 sequences are split into 32 for calibration and 32 held out (16 web and 16 chat, with 32{,}752 and 30{,}618 scored tokens). Held-out results are paired differences against the original model on the same sequences, with a bootstrap over sequences.

\paragraph{Accuracy.} All accuracy changes are measured against the original model evaluated in the same run. Unless stated otherwise, intervals on accuracy use a normal approximation to the paired difference.

\paragraph{Window.} The default window covers sublayers 8 to 83, where the ballast is seldom written. Before it, the ballast still receives write scalars of up to 0.45. After it, in the last twelve sublayers, it is written heavily again, with scalars above 1 at four of them. Inside the window, the write scalar exceeds 0.2 only at sublayers 44 and 76 (0.25 and 0.52). The size of the costs depends on this choice. Not reading the ballast costs more than not reading any other stream in every range that includes the middle of the network (Table~\ref{tab:ablate} for the default window). It costs $+9.86$ / $+10.18$ nats over all 96 sublayers, $+7.66$ / $+9.86$ in sublayers 4 to 87 and $+1.65$ / $+2.53$ in 16 to 79, against at most $+2.19$ / $+1.18$, $+1.35$ / $+0.57$ and $+0.70$ / $+0.43$ for the other streams.

\paragraph{Choosing the threshold on held-out questions.} We split the questions at random into halves and, on one half, select the largest threshold whose accuracy drop is at most 0.3 points. The first half selects $\tau=3\times10^{-3}$, which gives $+0.71$ $[+0.16,+1.26]$ on the second, and the second half selects $\tau=10^{-2}$, which gives $-1.15$ $[-1.81,-0.49]$ on the first. These two intervals come from a bootstrap over questions. Over 2{,}000 such splits, with each half selecting in turn, $\tau=3\times10^{-3}$ is chosen in 75.7\% of the 4{,}000 selections. It then changes accuracy on the other half by $+0.36$ points on average and never by less than $-0.3$. The other 24.3\% choose $\tau=10^{-2}$, with a mean of $-0.84$ and every change below $-0.3$. No selection falls inside the range we claim.

\paragraph{Calibration splits.} At $\tau=10^{-4}$ five splits (the even-numbered half, the odd-numbered half, two random halves, and one mixed web-and-chat half) select 67 to 70 writes, 66 in common. At $\tau=3\times10^{-3}$ four splits select 134 to 137, 134 in common.

\paragraph{Folding on questions and other domains.} Section~\ref{sec:bias} also folds the ballast's constant on the 3{,}644 questions (3{,}000 from MMLU and 644 from ARC-Challenge) and on two domains outside the calibration text. On the questions, with fixed vectors computed on web and chat text, folding lowers accuracy from 88.69\% to 85.13\%, by 3.57 points (95\% interval 2.71 to 4.42, with 194 questions lost and 64 gained). Removing the constant lowers it to 24.89\%. For the two domains the fixed vectors come from all 64 web and chat sequences, none of which is test text. On 16 sequences of Python code (32{,}752 scored tokens) folding costs $+0.370$ $[+0.326,+0.416]$ nats and removal $+5.04$. On 16 sequences of Chinese text (32{,}752 tokens) folding costs $+0.148$ $[+0.124,+0.174]$ and removal $+3.95$. The code is from the Python standard library, with a base loss of 0.068 nats per token.

\section{Anatomy of the Two Writes}
\label{app:anatomy}

Each large write is followed, two sublayers later, by a full-attention sublayer that reads the ballast with an unusually high gate, 0.55 and 0.62 against a window mean of 0.25. One could suppose that the write carries information for that sublayer, or that it raises that sublayer's gate.

\paragraph{The write is not specific to the sublayer that follows.} Hiding the write at sublayer 44 from the full-attention sublayer that follows costs $+0.0007$ nats ($[-0.0011,+0.0026]$), and hiding it from all other readers costs $+0.0089$. For sublayer 76 the costs are $+0.0068$ and $+0.0193$ (Fig.~\ref{fig:causal}c, Table~\ref{tab:handoff}). On the 3{,}644 questions the four conditions change accuracy by $-0.14$ to $+0.19$ points, and every interval contains zero. The first write is not used by the sublayer that follows it. The second is, and more than by an average reader, but hiding it from all the other readers together costs about three times as much.

\paragraph{The high gate is not caused by the write.} Removing the write at sublayer 44 leaves the gate of sublayer 46 on the ballast at 0.549 (from 0.550). Removing the write at sublayer 76 \emph{raises} the gate of sublayer 78 from 0.615 to 0.674 (Fig.~\ref{fig:causal}b). These two sublayers read the ballast heavily whether or not it was just written. These interventions are consistent with a bias that all readers share and that is refreshed rarely. The high gates at these sublayers are a separate effect that we do not study here.

\begin{table}[ht]
\caption{Writes into stream~2, and for comparison the writes into stream~1 one layer earlier. Energy is the mean squared norm of the write. The three shares split it into the squared norm of the mean write over all tokens, the mean squared deviation of each document's mean write from that mean, and the remainder, which varies between the tokens of a document. The last column is the cosine between the mean of the write and the stream's constant at window entry.}
\label{tab:writes}
\begin{center}
\begin{small}
\begin{tabular}{lccccc}
\toprule
Write & Energy & All tokens & Per document & Per token & Cosine\\
\midrule
Sublayer 44 $\to$ stream 2 & 1.69 & 65\% & 4\% & 31\% & +0.90\\
Sublayer 76 $\to$ stream 2 & 2.37 & 43\% & 3\% & 54\% & \m0.69\\
Sublayer 86 $\to$ stream 2 (after the window) & 13.2 & 42\% & 5\% & 53\% & +0.27\\
\midrule
Sublayer 42 $\to$ stream 1 & 0.45 & 20\% & 9\% & 71\% & \m0.12\\
Sublayer 74 $\to$ stream 1 & 22.3 & 19\% & 14\% & 67\% & +0.02\\
\bottomrule
\end{tabular}
\end{small}
\end{center}
\end{table}

Table~\ref{tab:writes} splits each large write into a part shared by all tokens, a part shared by the tokens of one document, and a part that varies from token to token. The first write renews the constant and the second opposes it. Unlike massive activations \citep{sun}, the constant is not concentrated in a few coordinates. Of the 2{,}560 coordinates, the 16 largest hold only 20\% of its energy, and removing those costs +0.02 / +0.00 nats.

\paragraph{Where the constant comes from.} The state at window entry is the token embedding plus what each of sublayers 0 to 7 adds to it, together with the per-layer embedding added at layer 1, which contains the n-gram embedding. Projecting the token mean of each term on the ballast's constant at window entry and dividing by the constant's squared norm gives shares that sum to one. Over all 64 sequences (131{,}072 tokens) the two sublayers of layer 0 contribute 25.7\% and 50.5\%, sublayer 5 contributes 19.4\%, the per-layer embedding 6.3\% and the token embedding $-1.6\%$. Every other sublayer contributes at most 0.2\% in absolute value. The decomposition is exact up to a relative residual of $1.3\times10^{-12}$. The calibration sequences, the held-out sequences, and positions from 16 on give shares within 0.002 of these.

Both large writes come from linear-attention sublayers, but the attention type is not what matters. In the window, 27 of the 29 linear-attention sublayers write almost nothing to this stream, and the first large write after the window comes from a full-attention sublayer, with a write scalar of 1.08. Letting the readers inside the window see only the entry value, with the state still written, costs +0.03 / +0.01 nats and 1.3 points of accuracy. Freezing the state as well costs +0.09 / +0.04 and 1.9 points.

\begin{table}[ht]
\caption{Hiding one write from one group of readers. \dn{} on held-out sequences and change in accuracy on 3{,}644 questions, with 95\% intervals.}
\label{tab:handoff}
\begin{center}
\begin{small}
\resizebox{\textwidth}{!}{%
\begin{tabular}{lccc}
\toprule
The write is hidden from & Web & Chat & Accuracy (points)\\
\midrule
Sublayer 44: only the next full-attention sublayer & +0.0007 [\m0.0011, +0.0026] & +0.0000 [\m0.0005, +0.0005] & \m0.14 [\m0.45, +0.17]\\
Sublayer 44: every other reader & +0.0089 [+0.0059, +0.0118] & +0.0037 [+0.0028, +0.0047] & +0.19 [\m0.23, +0.61]\\
Sublayer 76: only the next full-attention sublayer & +0.0068 [+0.0049, +0.0087] & +0.0012 [\m0.0000, +0.0025] & +0.08 [\m0.27, +0.44]\\
Sublayer 76: every other reader & +0.0193 [+0.0143, +0.0248] & +0.0041 [+0.0027, +0.0054] & \m0.05 [\m0.42, +0.31]\\
\bottomrule
\end{tabular}}
\end{small}
\end{center}
\end{table}

\section{Public Models}
\label{app:public}

\begin{table}[ht]
\caption{The threshold rule on public models. \dn{} when the given share of writes with the lowest relative energy is skipped, and for two random sets of the same size. The energies are calibrated on the 32 even-numbered sequences and tested on the 32 odd-numbered ones. With no write skipped the change is exactly zero in all eight models.}
\label{tab:public}
\begin{center}
\begin{small}
\setlength{\tabcolsep}{3.5pt}
\begin{tabular}{lr cc cc cc cc cc}
\toprule
 & & \multicolumn{2}{c}{5\%} & \multicolumn{2}{c}{10\%} & \multicolumn{2}{c}{20\%} & \multicolumn{2}{c}{30\%} & \multicolumn{2}{c}{40\%}\\
Model & Writes & rule & random & rule & random & rule & random & rule & random & rule & random\\
\midrule
\input{gen/public_rows.tex} 
\bottomrule
\end{tabular}
\end{small}
\end{center}
\end{table}

All eight public models are run on 64 sequences of 1{,}024 tokens drawn from arXiv papers, C4 web text and PG-19 books, each tokenized with the model's own tokenizer. The window runs from sublayer $\mathrm{round}(0.08\,S)$ to $\mathrm{round}(0.87\,S)-1$ in a model with $S$ sublayers, the rule also used for Raon-1 mini. This gives sublayers 3 to 27 in the 16-layer models, 7 to 72 in the 42-layer models, 11 to 121 in the 70-layer models, 6 to 62 in the 781M model and 8 to 83 in the 3B model.

Table~\ref{tab:public} gives the numbers behind Fig.~\ref{fig:traffic}e. In the mHC-781M model the thresholds that correspond to shares of 5 to 30\% are between $5\times10^{-11}$ and $3\times10^{-6}$, so the writes skipped there are close to zero to begin with. At 40\% the threshold is $5\times10^{-5}$.

The mHC-3B row uses the same script and split, on the same texts tokenized with its own tokenizer. Fig.~\ref{fig:traffic}e does not include it.

\begin{figure}[ht]\centering\includegraphics[width=\textwidth]{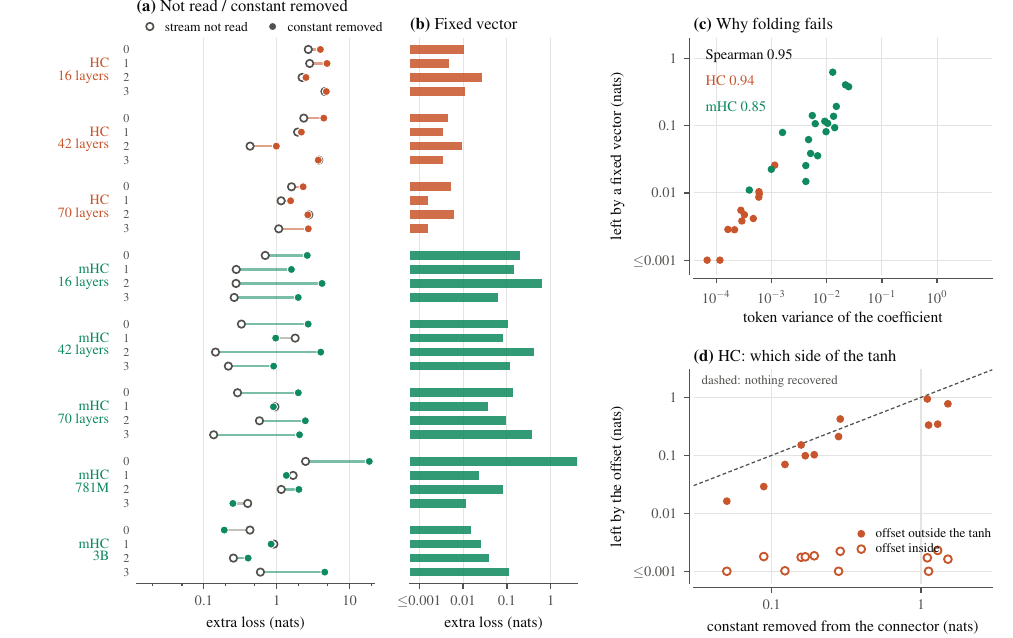}
\caption{\textbf{Every stream of the eight public models.} (a) Extra loss when a stream is not read (open) and when its constant is removed from all readers (filled). The line is colored where removing the constant costs more, in 24 of 32 streams. (b) Loss left when the constant at the block input is replaced by a fixed vector. (c) That loss against the token variance of the coefficient with which the constant enters the block input, with rank correlations. (d) In the Hyper-Connection models, loss left by a fixed offset outside the tanh of the connector (filled) and inside it (open), against the cost of removing the constant from the connector. Values at or below 0.001 nats sit on the floor.}\label{fig:public}\end{figure}

Fig.~\ref{fig:public} and Table~\ref{tab:public-streams} give the measurements behind Section~\ref{sec:public}, stream by stream. They bear out the two conditions of Proposition~\ref{prop:fold}. First, a fixed bias added after a nonlinearity cannot reproduce a constant that enters before it. In the HC models, a fixed offset outside the tanh of the connector leaves 62\% of the damage on average, 27\% to 147\% over the 12 streams. The same offset inside the tanh changes the loss by at most 0.002 nats in each of the 12 streams. Second, the replacement is exact only when the constant's coefficient does not vary over tokens. Accordingly, the token variance of each stream's coefficient at the block input ranks the damage left by a fixed vector, with a Spearman correlation of 0.95 over the 32 streams (0.94 within the HC models, 0.85 within the mHC models).

\begin{table}[ht]
\caption{Every stream of the eight public models. $\bar w$: mean read weight, the counterpart of the mean read gate. Const.: share of the block input that comes from the stream's constant. Then \dn{} for not reading the stream, removing its constant from all readers, from the block input only, the block input with a fixed vector, the connector only (with the original norm), the connector with a fixed offset (outside the tanh in HC and before the sigmoid in mHC), and the offset inside the tanh (HC only). Var: token variance of the constant's coefficient in the block input. $\checkmark$: removing the constant costs more than not reading the stream (24 of 32). The correlations given above use unrounded values, and the rounded values printed here give 0.96, 0.94 and 0.86. The stream with the lowest read weight is also found from unrounded values. In HC 400M/42, stream~3 (0.376) is below stream~1 (0.384).}
\label{tab:public-streams}
\begin{center}
\begin{small}
\resizebox{\textwidth}{!}{%
\begin{tabular}{@{}llrrrrrrrrrrc@{}}
\toprule
Model & Stream & $\bar w$ & Const. & Not read & Constant & Block & Fixed & Connector & Offset & Inside & Var & \\
\midrule
\input{gen/public_streams_rows_ours.tex} 
\bottomrule
\end{tabular}}
\end{small}
\end{center}
\end{table}

\paragraph{How the bias is split across streams.} Table~\ref{tab:share} comes from a separate run on all eight models, with the same window as above and 64 sequences. It uses the same text as Table~\ref{tab:public-streams}. The arms that the two tables share agree to within 0.03 nats. The arms of Table~\ref{tab:share} are compared within this run. Keeping one stream's constant means removing the constants of the other three streams from every reader. The cosines are those between the token means of the four streams, averaged over the sublayers of the window. In the 3B model the constants are also aligned, yet stream 3 alone recovers 77\%. A shared direction thus does not by itself imply that the bias is spread over the streams. Folding all four constants at both readers at once costs 0.72 to 16.6 nats. The comparable figure in Qwen3.8-Flash-Next, for the ballast's constant alone, is 0.08 (Table~\ref{tab:readers}). This agrees with Proposition~\ref{prop:fold}, since in these models the constant enters the connector before a nonlinearity and with a coefficient that varies over tokens. In this run, the stream whose constant supplies the most to the block input is again the most costly to stop reading in 5 of the 8 models. The stream with the lowest read weight is the most costly in 2 of the 8, as in Table~\ref{tab:public-streams}.

\begin{table}[ht]
\caption{How the bias is split across the four streams of the public models. \dn{} for removing all four constants, for keeping only the constant of the stream that recovers most (Kept), the share of the first cost that this recovers, the range of pairwise cosines between the four constants, and for folding all four constants at the connector, at the block input, or at both. For the fold at the connector, the normalization is computed on the state without the constants, whereas the connector columns of Table~\ref{tab:public-streams} keep the original normalization and treat one stream at a time.}
\label{tab:share}
\begin{center}
\begin{small}
\begin{tabular}{@{}lcccccccc@{}}
\toprule
 & All & Kept & Only it & & & \multicolumn{3}{c}{Folded}\\
\cmidrule(l){7-9}
Model & removed & stream & kept & Recovered & Cosines & connector & block & both\\
\midrule
\input{gen/share_rows.tex} 
\bottomrule
\end{tabular}
\end{small}
\end{center}
\end{table}

\paragraph{Raon-1 mini.} We use the released checkpoint (revision 0e4f53b9) on the same 64 sequences as the public models, with a reference loss of 2.7389. Its window, sublayers 4 to 43 of 50, follows the same rule, fixed before the analysis. Besides the scalar read and write weights, the connector mixes the streams with a matrix whose input also has a static bias. Over the whole window, stream 2 has the lowest mean read weight (0.126, against 0.24 to 0.34), is the most costly to stop reading ($+1.72$ nats, against at most $+1.20$), and costs $+10.68$ when its constant is removed. Sublayer by sublayer the pattern does not hold. The least-read stream is the most costly to stop reading in only 4 of the 40 sublayers. Sublayers 28, 30, 34 and 38 read stream 2 with weights of 0.76 to 1.00, and not reading it in these four alone costs $+1.43$. In sublayers 28 to 43, keeping only its constant recovers 49\% of the cost of removing all four, and stream 0 recovers 39\%. Over the whole window, removing the constant of stream 2 alone costs 10.68 nats, 90\% of the cost of removing all four (11.84). Keeping only this constant recovers 16\% of that cost, with a 95\% interval of 14 to 18\%, and keeping only the constant of another stream recovers at most 1\%. The constant of stream 2 is thus necessary over the whole window but not sufficient. In sublayers 4 to 27, keeping only it recovers 76\%, and no other stream recovers more than 7\%. The split at sublayer 28 was chosen after seeing the read weights of the first run and fixed before the runs on each segment. A fixed vector in place of this constant at the connector leaves 0.70 nats over the whole window and 0.69 in sublayers 4 to 27. Zeroing the static biases inside the window costs $+0.30$ for the read weights, $+0.04$ for the write weights, $+0.00$ for the mixing matrix and $+0.40$ for all of them together.

\section{From-Scratch Models}
\label{app:scratch}
\setlength{\textfloatsep}{12pt plus 2pt minus 2pt}\setlength{\intextsep}{12pt plus 2pt minus 2pt}\setlength{\floatsep}{12pt plus 2pt minus 2pt}

\begin{table}[ht]
\caption{Held-out loss of the from-scratch runs reported in this paper. Runs in the last column come from a second hardware configuration and enter no loss mean or loss comparison. Parameters in millions. The row ``4 streams, no bias'' for the 12-layer models lists seeds 0, 2, 3 and 5 to 9, and seeds 1 and 4 are the two runs in the last column. Three same-seed reruns used only for analysis are not listed. They reach 2.8546 (biases, seed 0), 2.8596 (biases, seed 1, Table~\ref{tab:biassize}) and 2.8384 (reserved, $k=4$, seed 0).}
\label{tab:runs}
\begin{center}
\begin{small}
\resizebox{\textwidth}{!}{%
\begin{tabular}{@{}lrr p{6.4cm} c l@{}}
\toprule
Setting & Layers & Params & Seeds & Mean & Other runs\\
\midrule
\input{gen/scratch_rows_v15.tex} 
\bottomrule
\end{tabular}}
\end{small}
\end{center}
\end{table}

\paragraph{Analysis window.} For the from-scratch models the interventions of Section~\ref{sec:analysis} are applied in the middle two thirds of the sublayers. A model with $L$ layers has $2L$ sublayers, and the window runs from sublayer $L/3$ to $5L/3-1$, which gives sublayers 4 to 19 in a 12-layer model and 16 to 79 in a 48-layer model. In the models with biases, the gate network has a bias in each of its two linear layers, the write network has a bias before the division by $n$, and a learned bias vector is added to the block input.

\paragraph{Models of Table~\ref{tab:biaslr}.} The 24-layer models have the same width as the 12-layer models ($d=512$, 148M parameters) and are trained in the same way for 21{,}000 steps. Their window is sublayers 8 to 39. The bias learning rate multiplies the learning rate of every bias of the gate and write networks and of the block-input bias (65{,}696 parameters in a 12-layer model and 128{,}768 in a 24-layer model). The normalization learning rate multiplies the learning rate of the 52{,}736 normalization weights of the 12-layer model. The losses of all these runs are listed in Table~\ref{tab:runs}.

\paragraph{Size of the learned biases.} For every Gated Residual module we take the norm of the block-input bias, of the bias in the first layer of the gate network and of the bias of the write network. We compare each with the norm of the constant term that the fixed-vector stream supplies at the same place in the model with a fixed read gate (Table~\ref{tab:runs}). At the block input this term is the gated normalized vector divided by $n$. In the two networks it is the product of the weights on that stream with the normalized vector. Ratios are taken module by module after averaging the runs of a setting, and Table~\ref{tab:biassize} gives their median over the 25 modules (the 24 sublayers and the final readout to the output layer), or 24 for the write network, which the readout lacks. Only parameters are compared, so the token parts play no role. For the 24-layer models there is no fixed-vector model, and we report norms. At the default rate, the median norm over the modules is 1.44 to 1.59 for the gate bias, 0.64 to 0.69 for the write bias, and 2.14 to 2.26 for the block-input bias across the three seeds. At 10 times, it is 12.4 to 12.9, 8.35 to 8.87, and 7.20 to 7.95. At 100 times, it is 88.8 to 92.8, 26.6 to 28.4, and 12.0 to 12.8. Per seed, the median norm at 100 times is 57 to 62 times the default for the gate bias and 39 to 44 times for the write bias. At 10 times, it is 7.8 to 9.0 times and 12.5 to 13.8 times.

\begin{table}[ht]
\caption{Median ratio of each learned bias to the constant term of the fixed-vector stream, with the range over modules in brackets. The default rate uses four runs, the three seeds and a rerun of seed 1.}
\label{tab:biassize}
\begin{center}
\begin{small}
\begin{tabular}{@{}rrccc@{}}
\toprule
Bias LR & Runs & Block input & Gate network & Write network\\
\midrule
1 & 4 & 0.955 [0.58, 1.27] & 0.034 [0.018, 0.39] & 0.037 [0.012, 0.14]\\
10 & 3 & 2.40 [0.39, 4.07] & 0.32 [0.14, 0.67] & 0.51 [0.25, 1.13]\\
100 & 3 & 4.25 [1.85, 8.47] & 1.57 [0.66, 3.25] & 1.36 [0.28, 2.52]\\
\bottomrule
\end{tabular}
\end{small}
\end{center}
\end{table}

\begin{figure}[ht]\centering\includegraphics[width=0.96\textwidth]{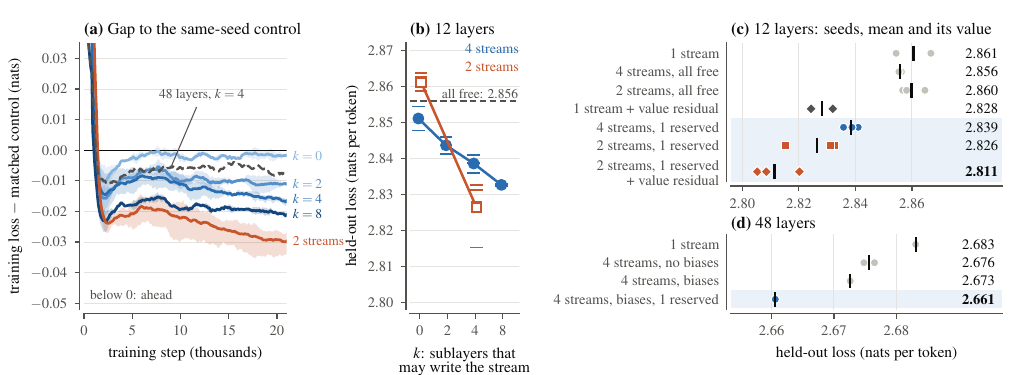}
\caption{\textbf{Reserving a stream for the first $k$ sublayers lowers the loss.} (a) Training loss minus that of the same-seed model with four free streams and biases, on identical batches (rolling mean over 1{,}500 steps, with bands spanning the seeds). The gap opens early and persists. For the two-stream model it keeps growing. Dashed: the 48-layer pair, one seed. (b) Held-out loss of the 12-layer models against $k$. Ticks are seeds and markers are means. The two-stream model at $k=0$ keeps only the embeddings in its second stream. (c, d) Every variant with 12 and with 48 layers. In (c) every multi-stream model has biases and the single-stream models have none. Dots are seeds and the bar is the mean (printed on the right). Shading marks a reserved stream ($k=4$).}\label{fig:scratch}\end{figure}

\begin{table}[ht]
\caption{\textbf{A stream reserved for early sublayers acquires a constant that its readers rely on.} Reliance on the constant of the steadiest, reserved or fixed-vector stream. Share: the constant's share of the stream's energy at window entry. Removed, Folded: \dn{} when the constant is removed or replaced by a fixed vector (range over the analyzed checkpoints, whose number is in parentheses, on 32 test sequences). For Qwen3.8-Flash-Next, Removed uses all 64 sequences and Folded the 32 held-out ones (Table~\ref{tab:readers}). Loss: held-out loss, the Mean column of Table~\ref{tab:runs}, with the lowest in bold among the models shown. $k$: sublayers that may write the last stream.}
\label{tab:smallfn}
\begin{center}
\begin{small}
\setlength{\tabcolsep}{4pt}
\begin{tabular}{@{}lcccc@{}}
\toprule
Model (checkpoints) & Share & Removed & Folded & Loss\\
\midrule
\multicolumn{5}{@{}l}{\emph{12 layers}}\\
4 streams, no bias (9) & 0.08--0.20 & +0.06--0.47 & +0.02--0.06 & 2.857\\
4 streams, biases (5) & 0.08--0.21 & +0.04--0.11 & +0.02--0.03 & 2.856\\
\quad reserved, $k=0$ (2) & 0.02--0.03 & +0.007 & +0.006 & 2.851\\
\quad reserved, $k=2$ (2) & 0.22--0.23 & +0.17--0.20 & +0.02--0.03 & 2.844\\
\quad reserved, $k=4$ (3) & 0.20--0.22 & +0.40--0.57 & +0.04 & 2.839\\
\quad reserved, $k=8$ (2) & 0.12--0.13 & +0.24--0.29 & +0.04--0.05 & 2.833\\
\quad fixed-vector stream (3) & 1.00 & +1.56--2.27 & +0.10--0.12 & 2.837\\
2 streams, biases, $k=0$ (2) & 0.03 & +0.02--0.03 & +0.02 & 2.861\\
2 streams, biases, $k=4$ (3) & 0.31--0.32 & +1.42--1.61 & +0.09--0.11 & \textbf{2.826}\\
\midrule
\multicolumn{5}{@{}l}{\emph{48 layers}}\\
4 streams, no bias (2) & 0.09--0.15 & +0.04--0.22 & +0.02--0.05 & 2.676\\
4 streams, biases (1) & 0.11 & +0.07 & +0.06 & 2.673\\
\quad reserved, $k=4$ (1) & 0.42 & +1.16 & +0.02 & \textbf{2.661}\\
\midrule
Qwen3.8-Flash-Next & 0.58 & +4.09 & +0.08 & \\
\bottomrule
\end{tabular}
\end{small}
\end{center}
\end{table}

\paragraph{Reserving a stream.} Without any reservation, a rarely written stream already forms. The next-lowest window write scalar is 1.2 to 3.8 times the lowest (10.7 times in Qwen3.8-Flash-Next), and the constant of the steadiest stream is used far less (Table~\ref{tab:smallfn}). We then reserve the last stream. The first $k$ sublayers may write it, later ones may not, and every later sublayer still reads it through its gate. With four streams, biases and $k=4$, held-out loss falls in all three seed pairs, by 0.0205, 0.0150 and 0.0166. The gap opens early in training and stays (Fig.~\ref{fig:scratch}a), and the gain grows with $k$ over the range tested. Mean loss is 2.8511, 2.8436, 2.8385 and 2.8326 for $k=0,2,4,8$ (Fig.~\ref{fig:scratch}b).

\paragraph{Control with two streams.} The gain could come from the reservation or simply from the extra stream. With two streams, one free and one never written, loss is 2.8586 and 2.8637, the level of a single-stream model (2.8544, 2.8667). Letting the first four sublayers write the second stream gives 2.8152, 2.8326 and 2.8312, whereas two free streams give 2.8567, 2.8581 and 2.8646. With the same seeds and parameter count, the reserved model is thus ahead by 0.0415, 0.0255 and 0.0334 (paired $t$-test, $p=0.02$). The gain comes from the reservation, and a second stream alone does not produce it (Fig.~\ref{fig:scratch}c).

\paragraph{The reserved stream acquires a constant.} We apply the test of Section~\ref{sec:bias} to these models. They rely on the reserved stream's constant even though they have explicit biases (Table~\ref{tab:smallfn}). Removing it costs 0.40 to 0.57 nats with four streams and 1.42 to 1.61 with two, against 0.04 to 0.11 for the steadiest stream of the unrestricted models with biases, and replacing it with a fixed vector recovers almost all of the loss. The early sublayers put the constant there. It holds 12 to 32\% of the stream's energy, against 2 to 3\% when the stream keeps only the embeddings. As in Qwen3.8-Flash-Next, the stream carries more than a bias. If every sublayer from the $k$-th on sees only the constant, the loss of the four-stream models with $k=4$ rises by 0.73 to 0.82 nats (Table~\ref{tab:decomp}). The test thus shows that a steady stream is useful and comes to hold a constant, but not that the gain comes from the constant alone. In the three four-stream models with $k=4$, the reserved stream has the lowest mean read gate in the window, 0.30 to 0.31 against 0.39 to 0.58, and is the least costly to stop reading, 0.10 to 0.13 nats against 0.39 to 1.34. Removing all four constants costs 1.58 to 1.89 nats. Keeping only the constant of the reserved stream recovers 54 to 65\% of that cost, against 29 to 41\% for any other stream. A rerun of seed 0 shows the same pattern.

\paragraph{A stream holding only a fixed vector.} We replace the reserved stream by a learned vector that no sublayer writes and every sublayer reads through its gate. With four streams and biases, held-out loss is 2.8353, 2.8445 and 2.8320, lower than that of the model without a reserved stream by 0.0210, 0.0115 and 0.0234 with the same seeds. The mean, 2.8373, differs from that of the reserved model with $k=4$ (2.8385) by 0.0012, below our noise level. Removing the vector costs 1.56 to 2.27 nats, and folding it costs 0.10 to 0.12 (Table~\ref{tab:smallfn}). In these models a stream that holds only a constant thus gives the gain of a reserved stream.

\paragraph{Comparison with value residual learning.} Value residual learning \citep{valueres} feeds the attention values of the first layer to every later layer of a single-stream model. Its held-out loss is 2.8243 and 2.8320, lower (better) than that of the four-stream reserved model and on par with that of the two-stream one, so a reserved stream is not the cheapest way to give later layers early per-token information. The two may be complementary. Adding value residuals to the two-stream reserved model (22 more parameters) lowers held-out loss in all three seed pairs, by 0.0099, 0.0241 and 0.0110 (paired $t$-test, $p=0.08$).

\paragraph{48 layers.} For the 48-layer model (245M parameters) with biases and four free streams, held-out loss is 2.6726, and reserving one stream for the first four sublayers gives 2.6606, a gain of 0.012 on one seed pair (Fig.~\ref{fig:scratch}a,d). On identical batches the training-loss gap between the two is 0.005 to 0.006 between steps 5{,}000 and 19{,}000 and 0.008 over the last 2{,}000 steps. At the default learning rate, biases alone account for little, since without them two seeds reach 2.6748 and 2.6765. Removing the reserved stream's constant costs 1.16 nats, and a fixed vector recovers all but 0.02. In the reserved-stream model the gate and write networks lose 0.011 nats when they see a fixed vector in place of the stream.

\paragraph{Training setup.} All from-scratch models use a learning rate of $1.5\times10^{-3}$ with a linear warm-up over 300 steps and a cosine decay to a tenth of the peak, gradient clipping at norm 1.0, 16-bit floating-point autocast and compiled models. AdamW \citep{adamw} with $(\beta_1,\beta_2)=(0.9,0.95)$ trains the parameters that Muon does not, with weight decay 0.1 on its matrices, such as the embeddings, and none on biases and normalization weights. Muon \citep{muon} with momentum 0.95 and weight decay 0.1 trains the hidden matrices. The last two million tokens of the corpus are held out. Held-out loss is the mean over the first 64 sequences of 1{,}024 tokens of that part (65{,}536 tokens), measured once at the end of training.

\paragraph{Hardware.} Every paired comparison uses runs from one hardware configuration, on which a seed fixes the initial weights and the data order. Retraining with the same seed changes held-out loss by at most 0.0045 over nine pairs.

\paragraph{Single-stream baselines.} All runs use the single-stream model of Table~\ref{tab:runs} (93.2M parameters) and the same training setup. Value residual learning replaces the attention values $v^{(l)}$ of every layer $l$ after the first by $\lambda_1 v^{(l)}+\lambda_2 v^{(1)}$, with both coefficients learned and initialized at 0.5. Its held-out loss is 2.8243 and 2.8320 for seeds 0 and 1, against 2.8544 and 2.8667 for the plain single-stream model. These single-stream models are plain pre-norm Transformers without the read gates, write scalars and block-input biases of the multi-stream models, so comparisons across the two groups also carry that difference.

\paragraph{Constants in single-stream models.} Section~\ref{sec:early} applies the test of Section~\ref{sec:bias} to four single-stream checkpoints of Table~\ref{tab:runs}, three with 12 layers and one with 48. Averaged over the sublayers of the window, the mean over tokens holds 45.4\%, 45.4\%, 46.3\% and 54.4\% of the energy of the stream (55.2\%, 54.8\%, 55.4\% and 80.1\% at window entry). Removing it costs $+5.711$, $+6.028$, $+6.315$ and $+5.260$ nats, and a fixed vector in its place costs $+0.0305$, $+0.0356$, $+0.0311$ and $+0.0722$.

\begin{table}[ht]
\caption{What the readers use in a reserved stream. Every sublayer from the $k$-th on reads the reserved stream as its constant alone (the token mean on calibration sequences), as the constant plus its token part shuffled across positions within the sequence, as the token part alone, or as zero. The state itself and the final readout to the output layer are unchanged. \dn{} in nats on 32 held-out sequences, and every 95\% interval excludes zero. Loss: loss of the unmodified model on these sequences, not the held-out loss of Table~\ref{tab:runs}. The replacement acts from sublayer $k$ to the output, whereas Table~\ref{tab:smallfn} applies the test of Section~\ref{sec:bias} inside the analysis window, so the costs here are larger.}
\label{tab:decomp}
\begin{center}
\begin{small}
\begin{tabular}{@{}lcccccc@{}}
\toprule
Model & Seed & Loss & Constant only & Shuffled & Constant removed & Zero\\
\midrule
4 streams, $k=4$ & 0 & 2.848 & $+0.79$ & $+0.93$ & $+1.46$ & $+1.27$\\
4 streams, $k=4$ & 1 & 2.854 & $+0.73$ & $+0.92$ & $+1.39$ & $+1.42$\\
4 streams, $k=4$ & 2 & 2.850 & $+0.82$ & $+0.88$ & $+1.65$ & $+1.70$\\
4 streams, $k=8$ & 0 & 2.846 & $+1.26$ & $+1.31$ & $+0.74$ & $+1.17$\\
4 streams, $k=8$ & 1 & 2.845 & $+1.01$ & $+1.13$ & $+0.93$ & $+1.22$\\
2 streams, $k=4$ & 0 & 2.829 & $+3.77$ & $+3.43$ & $+2.88$ & $+4.66$\\
2 streams, $k=4$ & 1 & 2.846 & $+3.63$ & $+3.49$ & $+2.90$ & $+5.31$\\
2 streams, $k=4$ & 2 & 2.844 & $+3.62$ & $+3.47$ & $+3.42$ & $+5.41$\\
2 streams, $k=4$, value residual & 0 & 2.820 & $+3.72$ & $+3.48$ & $+2.07$ & $+3.10$\\
2 streams, $k=4$, value residual & 1 & 2.816 & $+4.01$ & $+3.47$ & $+2.19$ & $+3.57$\\
2 streams, $k=4$, value residual & 2 & 2.835 & $+3.21$ & $+3.62$ & $+2.02$ & $+3.56$\\
48 layers, 4 streams, $k=4$ & 0 & 2.675 & $+0.34$ & $+0.60$ & $+2.89$ & $+4.96$\\
\bottomrule
\end{tabular}
\end{small}
\end{center}
\end{table}

\end{document}

%% file: gen/public_rows.tex
mHC, 781M & 288 & $0.000$ & 0.04, 0.10 & $0.000$ & 1.36, 2.47 & $0.000$ & 2.84, 4.26 & $+0.002$ & 2.63, 2.99 & $+0.029$ & 3.60, 4.41 \\
mHC, 16 layers & 128 & $0.000$ & 0.04, 0.17 & $0.000$ & 0.06, 0.18 & $+0.009$ & 1.39, 2.12 & $+0.028$ & 0.58, 3.85 & $+0.192$ & 1.55, 1.76 \\
mHC, 42 layers & 336 & $0.000$ & 0.09, 0.10 & $0.000$ & 0.10, 4.48 & $+0.007$ & 0.39, 4.40 & $+0.035$ & 0.76, 4.01 & $+0.113$ & 1.36, 2.55 \\
mHC, 70 layers & 560 & $0.000$ & 0.77, 0.82 & $0.000$ & 0.27, 0.60 & $+0.004$ & 0.65, 1.54 & $+0.015$ & 0.50, 3.15 & $+0.050$ & 1.94, 3.97 \\
mHC, 3B & 384 & $0.000$ & 0.02, 0.03 & $0.000$ & 0.21, 0.34 & $+0.002$ & 0.49, 0.77 & $+0.008$ & 2.26, 2.43 & $+0.033$ & 2.22, 2.44 \\
HC, 16 layers & 128 & $+0.116$ & 6.60, 8.68 & $+0.237$ & 2.83, 6.49 & $+0.661$ & 4.97, 5.33 & $+4.214$ & 6.88, 7.27 & $+4.628$ & 8.11, 9.43 \\
HC, 42 layers & 336 & $+0.074$ & 0.38, 2.40 & $+0.185$ & 3.32, 6.27 & $+0.696$ & 6.44, 7.13 & $+1.523$ & 7.36, 10.55 & $+3.124$ & 7.11, 9.37 \\
HC, 70 layers & 560 & $+0.009$ & 3.64, 5.23 & $+0.047$ & 5.57, 6.40 & $+0.167$ & 5.69, 6.21 & $+0.371$ & 7.31, 8.36 & $+1.028$ & 7.20, 8.00 \\

%% file: gen/public_streams_rows_ours.tex
HC 400M/16 & 0 & 0.44 & 0.38 & +2.71 & +3.97 & +5.41 & +0.010 & +1.29 & +0.346 & +0.002 & 6.0e-04 & $\checkmark$ \\
 & 1 & 0.33 & 0.26 & +2.83 & +4.89 & +3.63 & +0.004 & +1.10 & +0.940 & $-$0.002 & 4.7e-04 & $\checkmark$ \\
 & 2 & 0.29 & 0.01 & +2.23 & +2.52 & +4.95 & +0.026 & +1.12 & +0.333 & $-$0.000 & 1.1e-03 & $\checkmark$ \\
 & 3 & 0.42 & 0.35 & +4.58 & +4.78 & +4.62 & +0.010 & +1.51 & +0.775 & +0.002 & 5.9e-04 & $\checkmark$ \\
\addlinespace
HC 400M/42 & 0 & 0.46 & 0.37 & +2.35 & +4.42 & +4.53 & +0.004 & +0.28 & +0.211 & +0.001 & 2.9e-04 & $\checkmark$ \\
 & 1 & 0.38 & 0.15 & +1.93 & +2.18 & +2.62 & +0.003 & +0.19 & +0.103 & +0.002 & 1.6e-04 & $\checkmark$ \\
 & 2 & 0.39 & 0.26 & +0.43 & +0.99 & +2.65 & +0.009 & +0.29 & +0.424 & +0.002 & 5.9e-04 & $\checkmark$ \\
 & 3 & 0.38 & 0.22 & +3.77 & +3.71 & +3.88 & +0.003 & +0.16 & +0.151 & +0.002 & 2.1e-04 &  \\
\addlinespace
HC 400M/70 & 0 & 0.32 & 0.26 & +1.60 & +2.30 & +3.68 & +0.005 & +0.17 & +0.099 & +0.002 & 3.2e-04 & $\checkmark$ \\
 & 1 & 0.33 & 0.20 & +1.15 & +1.55 & +1.77 & +0.000 & +0.05 & +0.016 & $-$0.001 & 6.8e-05 & $\checkmark$ \\
 & 2 & 0.38 & 0.33 & +2.75 & +2.67 & +3.79 & +0.006 & +0.12 & +0.070 & +0.001 & 2.8e-04 &  \\
 & 3 & 0.41 & 0.21 & +1.07 & +2.71 & +2.99 & +0.001 & +0.09 & +0.029 & +0.002 & 1.2e-04 & $\checkmark$ \\
\addlinespace
mHC 400M/16 & 0 & 0.35 & 0.31 & +0.70 & +2.62 & +2.20 & +0.194 & +0.23 & +0.002 & -- & 1.5e-02 & $\checkmark$ \\
 & 1 & 0.40 & 0.25 & +0.28 & +1.59 & +1.38 & +0.142 & +0.10 & +0.002 & -- & 5.5e-03 & $\checkmark$ \\
 & 2 & 0.13 & 0.15 & +0.28 & +4.18 & +2.00 & +0.624 & +3.26 & +0.047 & -- & 1.3e-02 & $\checkmark$ \\
 & 3 & 0.55 & 0.29 & +0.26 & +1.97 & +1.46 & +0.062 & +0.06 & +0.001 & -- & 4.7e-03 & $\checkmark$ \\
\addlinespace
mHC 400M/42 & 0 & 0.25 & 0.18 & +0.33 & +2.69 & +2.24 & +0.107 & +1.87 & +0.010 & -- & 6.2e-03 & $\checkmark$ \\
 & 1 & 0.48 & 0.34 & +1.79 & +0.97 & +1.27 & +0.081 & +0.10 & +0.003 & -- & 9.7e-03 &  \\
 & 2 & 0.26 & 0.28 & +0.14 & +4.01 & +3.89 & +0.405 & +2.28 & +0.017 & -- & 2.2e-02 & $\checkmark$ \\
 & 3 & 0.45 & 0.20 & +0.22 & +0.91 & +0.62 & +0.116 & +0.04 & $-$0.000 & -- & 9.2e-03 & $\checkmark$ \\
\addlinespace
mHC 400M/70 & 0 & 0.09 & 0.12 & +0.29 & +1.98 & +1.57 & +0.138 & +1.41 & +0.015 & -- & 1.3e-02 & $\checkmark$ \\
 & 1 & 0.58 & 0.31 & +0.94 & +0.90 & +1.09 & +0.036 & +0.05 & +0.001 & -- & 6.8e-03 &  \\
 & 2 & 0.40 & 0.34 & +0.58 & +2.47 & +4.05 & +0.094 & +0.21 & +0.002 & -- & 1.4e-02 & $\checkmark$ \\
 & 3 & 0.31 & 0.23 & +0.14 & +2.05 & +0.90 & +0.380 & +0.08 & +0.000 & -- & 2.5e-02 & $\checkmark$ \\
\addlinespace
mHC 3B & 0 & 0.37 & 0.26 & +0.43 & +0.19 & +0.18 & +0.015 & +0.03 & +0.000 & -- & 4.2e-03 &  \\
 & 1 & 0.54 & 0.38 & +0.91 & +0.84 & +1.00 & +0.026 & +0.02 & +0.001 & -- & 4.2e-03 &  \\
 & 2 & 0.15 & 0.23 & +0.25 & +0.40 & +0.88 & +0.039 & +0.05 & +0.001 & -- & 5.1e-03 & $\checkmark$ \\
 & 3 & 0.09 & 0.14 & +0.60 & +4.56 & +0.10 & +0.109 & +4.03 & +0.035 & -- & 1.0e-02 & $\checkmark$ \\
\addlinespace
mHC 781M & 0 & 0.19 & 0.64 & +2.49 & +18.59 & +8.18 & +5.938 & +7.43 & +4.013 & -- & 5.7e+00 & $\checkmark$ \\
 & 1 & 0.41 & 0.13 & +1.68 & +1.35 & +1.83 & +0.022 & +0.52 & +0.017 & -- & 9.9e-04 &  \\
 & 2 & 0.53 & 0.16 & +1.15 & +2.01 & +0.47 & +0.079 & +1.46 & +0.002 & -- & 1.6e-03 & $\checkmark$ \\
 & 3 & 0.52 & 0.07 & +0.40 & +0.25 & +0.36 & +0.011 & +0.02 & $-$0.001 & -- & 4.0e-04 &  \\

%% file: gen/share_rows.tex
HC, 16 layers & +5.43 & 2 & +5.35 & 2\% & $+0.84$ to $+0.97$ & +1.90 & +0.11 & +2.08 \\
HC, 42 layers & +6.50 & 0 & +5.53 & 15\% & $+0.63$ to $+0.98$ & +3.19 & +0.05 & +3.23 \\
HC, 70 layers & +6.55 & 3 & +5.02 & 23\% & $+0.72$ to $+1.00$ & +1.57 & +0.02 & +1.68 \\
mHC, 16 layers & +6.08 & 3 & +4.59 & 24\% & $+0.93$ to $+0.98$ & +0.88 & +0.54 & +3.27 \\
mHC, 42 layers & +5.06 & 2 & +3.58 & 29\% & $+0.96$ to $+0.98$ & +1.81 & +0.58 & +3.44 \\
mHC, 70 layers & +5.13 & 3 & +3.23 & 37\% & $+0.88$ to $+0.95$ & +1.73 & +0.57 & +2.68 \\
mHC, 3B & +7.45 & 3 & +1.68 & 77\% & $+0.78$ to $+0.95$ & +0.25 & +0.46 & +0.72 \\
mHC, 781M & +41.55 & 0 & +4.31 & 90\% & $-0.05$ to $+0.60$ & +2.41 & +4.51 & +16.61 \\

%% file: gen/scratch_rows_v15.tex
Single stream & 12 & 93.2 & 2.8544, 2.8667 & 2.8606 & 2.8741 \\
Single stream, value residual & 12 & 93.2 & 2.8243, 2.8320 & 2.8282 & -- \\
4 streams, no bias & 12 & 100.0 & 2.8540, 2.8522, 2.8458, 2.8576, 2.8574, 2.8735, 2.8655, 2.8496 & 2.8570 & 2.8591, 2.8691 \\
4 streams, no bias, rerun of seeds 5 to 7 & 12 & 100.0 & 2.8569, 2.8576, 2.8691 & 2.8612 & -- \\
4 streams, biases & 12 & 100.1 & 2.8563, 2.8560, 2.8554 & 2.8559 & 2.8589, 2.8654 \\
4 streams, biases, bias LR $\times10$ & 12 & 100.1 & 2.8291, 2.8295, 2.8324 & 2.8303 & -- \\
4 streams, biases, bias LR $\times100$ & 12 & 100.1 & 2.8184, 2.8324, 2.8317 & 2.8275 & -- \\
4 streams, biases, normalization LR $\times100$ & 12 & 100.1 & 2.8638, 2.8627, 2.8661 & 2.8642 & -- \\
4 streams, biases, fixed-vector stream & 12 & 100.1 & 2.8353, 2.8445, 2.8320 & 2.8373 & -- \\
4 streams, biases, fixed-vector stream, fixed gate & 12 & 100.1 & 2.8373, 2.8381, 2.8387 & 2.8380 & -- \\
4 streams, biases, reserved, $k=0$ & 12 & 100.1 & 2.8477, 2.8544 & 2.8511 & -- \\
4 streams, biases, reserved, $k=2$ & 12 & 100.1 & 2.8413, 2.8459 & 2.8436 & -- \\
4 streams, biases, reserved, $k=4$ & 12 & 100.1 & 2.8358, 2.8410, 2.8388 & 2.8385 & -- \\
4 streams, biases, reserved, $k=8$ & 12 & 100.1 & 2.8323, 2.8329 & 2.8326 & -- \\
2 streams, biases, both free & 12 & 96.6 & 2.8567, 2.8581, 2.8646 & 2.8598 & -- \\
2 streams, biases, reserved, $k=0$ & 12 & 96.6 & 2.8586, 2.8637 & 2.8612 & -- \\
2 streams, biases, reserved, $k=4$ & 12 & 96.6 & 2.8152, 2.8326, 2.8312 & 2.8263 & -- \\
2 streams, biases, reserved, $k=4$, value residual & 12 & 96.6 & 2.8053, 2.8085, 2.8202 & 2.8113 & -- \\
4 streams, no bias & 24 & 148.2 & 2.7496, 2.7682, 2.7724, 2.7635, 2.7711, 2.7655 & 2.7651 & -- \\
4 streams, no bias, rerun & 24 & 148.2 & 2.7487, 2.7710, 2.7769 & 2.7655 & -- \\
4 streams, biases & 24 & 148.3 & 2.7517, 2.7653, 2.7599 & 2.7590 & -- \\
4 streams, biases, bias LR $\times10$ & 24 & 148.3 & 2.7289, 2.7457, 2.7417 & 2.7388 & -- \\
4 streams, biases, bias LR $\times100$ & 24 & 148.3 & 2.7368, 2.7374, 2.7458 & 2.7400 & -- \\
4 streams, no bias & 48 & 244.7 & 2.6748, 2.6765 & 2.6757 & -- \\
Single stream & 48 & 218.3 & 2.6831 & 2.6831 & -- \\
4 streams, biases & 48 & 244.9 & 2.6726 & 2.6726 & -- \\
4 streams, biases, reserved, $k=4$ & 48 & 244.9 & 2.6606 & 2.6606 & -- \\

%% file: main.bbl
\begin{thebibliography}{35}
\providecommand{\natexlab}[1]{#1}
\providecommand{\url}[1]{\texttt{#1}}
\expandafter\ifx\csname urlstyle\endcsname\relax
  \providecommand{\doi}[1]{doi: #1}\else
  \providecommand{\doi}{doi: \begingroup \urlstyle{rm}\Url}\fi

\bibitem[Alimaskina et~al.(2026{\natexlab{a}})Alimaskina, Kazarian, Molodtsov,
  and Beznosikov]{diffms}
Alimaskina, E., Kazarian, S., Molodtsov, G., and Beznosikov, A.
\newblock Multi-stream residual computation in diffusion language models.
\newblock \emph{arXiv preprint arXiv:2610.18407}, 2026{\natexlab{a}}.

\bibitem[Alimaskina et~al.(2026{\natexlab{b}})Alimaskina, Molodtsov, and
  Beznosikov]{alimaskina}
Alimaskina, E., Molodtsov, G., and Beznosikov, A.
\newblock Analyzing stream collapse in {H}yper-{C}onnections: From diagnosis to
  mitigation.
\newblock In \emph{ICML 2026 Workshop on Weight-Space Symmetries: from
  Foundations to Practical Applications}, 2026{\natexlab{b}}.
\newblock arXiv:2606.03483.

\bibitem[Clark et~al.(2018)Clark, Cowhey, Etzioni, Khot, Sabharwal, Schoenick,
  and Tafjord]{arc}
Clark, P., Cowhey, I., Etzioni, O., Khot, T., Sabharwal, A., Schoenick, C., and
  Tafjord, O.
\newblock Think you have solved question answering? {T}ry {ARC}, the {AI2}
  reasoning challenge.
\newblock \emph{arXiv preprint arXiv:1803.05457}, 2018.

\bibitem[Darcet et~al.(2024)Darcet, Oquab, Mairal, and Bojanowski]{darcet}
Darcet, T., Oquab, M., Mairal, J., and Bojanowski, P.
\newblock Vision transformers need registers.
\newblock In \emph{International Conference on Learning Representations}, 2024.
\newblock arXiv:2309.16588.

\bibitem[{DeepSeek-AI}(2026)]{deepseekv4}
{DeepSeek-AI}.
\newblock {DeepSeek-V4}: Towards highly efficient million-token context
  intelligence.
\newblock \emph{arXiv preprint arXiv:2606.19348}, 2026.

\bibitem[Dotzel et~al.(2024)Dotzel, Akhauri, AbouElhamayed, Jiang, Abdelfattah,
  and Zhang]{radial}
Dotzel, J., Akhauri, Y., AbouElhamayed, A.~S., Jiang, C., Abdelfattah, M., and
  Zhang, Z.
\newblock Radial networks: Dynamic layer routing for high-performance large
  language models.
\newblock \emph{arXiv preprint arXiv:2404.04900}, 2024.

\bibitem[Gu et~al.(2025)Gu, Pang, Du, Liu, Zhang, Du, Wang, and Lin]{gu}
Gu, X., Pang, T., Du, C., Liu, Q., Zhang, F., Du, C., Wang, Y., and Lin, M.
\newblock When attention sink emerges in language models: An empirical view.
\newblock In \emph{International Conference on Learning Representations}, 2025.
\newblock arXiv:2410.10781.

\bibitem[He et~al.(2016)He, Zhang, Ren, and Sun]{he}
He, K., Zhang, X., Ren, S., and Sun, J.
\newblock Deep residual learning for image recognition.
\newblock In \emph{Proceedings of the IEEE Conference on Computer Vision and
  Pattern Recognition}, 2016.
\newblock arXiv:1512.03385.

\bibitem[Heddes et~al.(2025)Heddes, Javanmard, Axiotis, Fu, Bateni, and
  Mirrokni]{dca}
Heddes, M., Javanmard, A., Axiotis, K., Fu, G., Bateni, M., and Mirrokni, V.
\newblock {DeepCrossAttention}: Supercharging transformer residual connections.
\newblock In \emph{Proceedings of the 42nd International Conference on Machine
  Learning}, 2025.
\newblock arXiv:2502.06785.

\bibitem[Hendrycks et~al.(2021)Hendrycks, Burns, Basart, Zou, Mazeika, Song,
  and Steinhardt]{mmlu}
Hendrycks, D., Burns, C., Basart, S., Zou, A., Mazeika, M., Song, D., and
  Steinhardt, J.
\newblock Measuring massive multitask language understanding.
\newblock In \emph{International Conference on Learning Representations}, 2021.
\newblock arXiv:2009.03300.

\bibitem[Jaiswal et~al.(2024)Jaiswal, Hu, Yin, Ro, Liu, Chen, and
  Akella]{ffnskip}
Jaiswal, A., Hu, B., Yin, L., Ro, Y., Liu, S., Chen, T., and Akella, A.
\newblock {FFN-SkipLLM}: A hidden gem for autoregressive decoding with adaptive
  feed forward skipping.
\newblock \emph{arXiv preprint arXiv:2404.03865}, 2024.

\bibitem[Jordan et~al.(2024)Jordan, Jin, Boza, You, Cesista, Newhouse, and
  Bernstein]{muon}
Jordan, K., Jin, Y., Boza, V., You, J., Cesista, F., Newhouse, L., and
  Bernstein, J.
\newblock Muon: An optimizer for hidden layers in neural networks.
\newblock \url{https://kellerjordan.github.io/posts/muon/}, 2024.

\bibitem[{Kimi Team}(2026)]{kimi}
{Kimi Team}.
\newblock Attention residuals.
\newblock \emph{arXiv preprint arXiv:2603.15031}, 2026.

\bibitem[{KRAFTON AI}(2026)]{raon}
{KRAFTON AI}.
\newblock {Raon-1 mini}.
\newblock \url{https://huggingface.co/KRAFTON/Raon-1-mini}, 2026.

\bibitem[Laitenberger et~al.(2026)Laitenberger, Kopiczko, Snoek, and
  Asano]{gateskip}
Laitenberger, F., Kopiczko, D., Snoek, C. G.~M., and Asano, Y.~M.
\newblock What layers when: Learning to skip compute in {LLMs} with residual
  gates.
\newblock In \emph{International Conference on Learning Representations}, 2026.
\newblock arXiv:2510.13876.

\bibitem[Loshchilov \& Hutter(2019)Loshchilov and Hutter]{adamw}
Loshchilov, I. and Hutter, F.
\newblock Decoupled weight decay regularization.
\newblock In \emph{International Conference on Learning Representations}, 2019.
\newblock arXiv:1711.05101.

\bibitem[Men et~al.(2024)Men, Xu, Zhang, Wang, Lin, Lu, Han, and
  Chen]{shortgpt}
Men, X., Xu, M., Zhang, Q., Wang, B., Lin, H., Lu, Y., Han, X., and Chen, W.
\newblock {ShortGPT}: Layers in large language models are more redundant than
  you expect.
\newblock \emph{arXiv preprint arXiv:2403.03853}, 2024.

\bibitem[Pagliardini et~al.(2024)Pagliardini, Mohtashami, Fleuret, and
  Jaggi]{denseformer}
Pagliardini, M., Mohtashami, A., Fleuret, F., and Jaggi, M.
\newblock {DenseFormer}: Enhancing information flow in transformers via depth
  weighted averaging.
\newblock In \emph{Advances in Neural Information Processing Systems 37}, 2024.
\newblock arXiv:2402.02622.

\bibitem[Peng et~al.(2026)Peng, Rai, Tseng, Wang, and Wu]{peng}
Peng, W., Rai, J., Tseng, K., Wang, S., and Wu, S.
\newblock Ablate and rescue: A causal analysis of residual stream
  {H}yper-{C}onnections.
\newblock \emph{arXiv preprint arXiv:2603.14833}, 2026.

\bibitem[Qin et~al.(2026)Qin, Zhang, Dai, Zou, Wu, Yang, Xia, Yao, Liu, and
  Yan]{msar}
Qin, X., Zhang, X., Dai, T., Zou, S., Wu, H., Yang, Y., Xia, Z., Yao, L., Liu,
  Y., and Yan, J.
\newblock Multi-stream attention residuals.
\newblock \emph{arXiv preprint arXiv:2610.13630}, 2026.

\bibitem[Qiu et~al.(2026)Qiu, Wang, Li, Li, Xu, Wang, Zhang, Men, Mao, Zhang,
  Zhou, Luo, Huang, Lian, Huang, Chen, Zhang, Xu, Wang, Chen, Wang, Jiang,
  Yuan, Sun, Jin, Zhang, Wang, Ren, Wang, Zhang, Dong, Cao, Ma, Mao, Zheng, and
  Liu]{qwen}
Qiu, Z., Wang, Z., Li, X., Li, Y., Xu, Y., Wang, Y., Zhang, H., Men, R., Mao,
  B., Zhang, C., Zhou, F., Luo, H., Huang, H., Lian, H., Huang, H., Chen, H.,
  Zhang, J., Xu, J., Wang, J., Chen, L., Wang, L., Jiang, L., Yuan, M., Sun,
  M., Jin, P., Zhang, S., Wang, S., Ren, X., Wang, Y., Zhang, Y., Dong, Y.,
  Cao, Y., Ma, Y., Mao, Y., Zheng, B., and Liu, D.
\newblock On the design of {Qwen3.8-Next} architecture: Evaluation, efficiency,
  and training stability.
\newblock \emph{arXiv preprint arXiv:2608.30320}, 2026.

\bibitem[{Realmbird}(2026)]{m781hf}
{Realmbird}.
\newblock {mhc-781m-mhc}.
\newblock \url{https://huggingface.co/Realmbird/mhc-781m-mhc}, 2026.

\bibitem[Soboleva et~al.(2023)Soboleva, Al-Khateeb, Myers, Steeves, Hestness,
  and Dey]{slimpajama}
Soboleva, D., Al-Khateeb, F., Myers, R., Steeves, J.~R., Hestness, J., and Dey,
  N.
\newblock {SlimPajama}: A {627B} token cleaned and deduplicated version of
  {RedPajama}.
\newblock
  \url{https://www.cerebras.ai/blog/slimpajama-a-627b-token-cleaned-and-deduplicated-version-of-redpajama},
  2023.

\bibitem[Sun et~al.(2024)Sun, Chen, Kolter, and Liu]{sun}
Sun, M., Chen, X., Kolter, J.~Z., and Liu, Z.
\newblock Massive activations in large language models.
\newblock In \emph{Conference on Language Modeling}, 2024.
\newblock arXiv:2402.17762.

\bibitem[Tuomi(2026)]{tuomi}
Tuomi, O.
\newblock Transformer {MLP} gate thresholds are couplings to a carried
  reference direction.
\newblock \emph{arXiv preprint arXiv:2609.31956}, 2026.

\bibitem[Vemula(2026)]{ledger}
Vemula, M.
\newblock Massive activations are architecturally robust: A controlled
  scratch/commitment residual stream test.
\newblock \emph{arXiv preprint arXiv:2606.20743}, 2026.

\bibitem[Wang et~al.(2026)Wang, Huang, Kang, Gonz{\'a}lez-Mart{\'i}nez, Liu,
  and Liu]{depthbench}
Wang, K., Huang, Y., Kang, J., Gonz{\'a}lez-Mart{\'i}nez, D., Liu, W., and Liu,
  S.
\newblock {DepthBench}: Measuring how residual connections enable more
  computational depth.
\newblock \emph{arXiv preprint arXiv:2609.32534}, 2026.

\bibitem[Xiao et~al.(2024)Xiao, Tian, Chen, Han, and Lewis]{xiao}
Xiao, G., Tian, Y., Chen, B., Han, S., and Lewis, M.
\newblock Efficient streaming language models with attention sinks.
\newblock In \emph{International Conference on Learning Representations}, 2024.
\newblock arXiv:2309.17453.

\bibitem[Xie et~al.(2025)Xie, Wei, Cao, Zhao, Deng, Li, Dai, Gao, Chang, Yu,
  Zhao, Zhou, Xu, Zhang, Zeng, Hu, Wang, Yuan, Wang, and Liang]{xie}
Xie, Z., Wei, Y., Cao, H., Zhao, C., Deng, C., Li, J., Dai, D., Gao, H., Chang,
  J., Yu, K., Zhao, L., Zhou, S., Xu, Z., Zhang, Z., Zeng, W., Hu, S., Wang,
  Y., Yuan, J., Wang, L., and Liang, W.
\newblock {mHC}: Manifold-constrained {H}yper-{C}onnections.
\newblock \emph{arXiv preprint arXiv:2512.24880}, 2025.

\bibitem[{zeng123}(2026)]{mhc3bhf}
{zeng123}.
\newblock {mHC-3B}.
\newblock \url{https://huggingface.co/zeng123/mHC-3B}, 2026.

\bibitem[Zhang et~al.(2026{\natexlab{a}})Zhang, Qin, Zou, Dai, Shi, Xia, Yang,
  Chen, Liu, Cheng, and Yan]{simplehc}
Zhang, X., Qin, X., Zou, S., Dai, T., Shi, B., Xia, Z., Yang, Y., Chen, Y.,
  Liu, Y., Cheng, Y., and Yan, J.
\newblock On the design of {H}yper-{C}onnections: Simplification, stability,
  and scalability.
\newblock \emph{arXiv preprint arXiv:2611.05984}, 2026{\natexlab{a}}.

\bibitem[Zhang et~al.(2026{\natexlab{b}})Zhang, Qin, Zou, Dai, Shi, Wu, Yang,
  Xia, Zhang, Yao, Liu, Cheng, and Yan]{xhc}
Zhang, X., Qin, X., Zou, S., Dai, T., Shi, X., Wu, H., Yang, Y., Xia, Z.,
  Zhang, S., Yao, L., Liu, Y., Cheng, Y., and Yan, J.
\newblock {xHC}: Expanded {H}yper-{C}onnections.
\newblock \emph{arXiv preprint arXiv:2607.14530}, 2026{\natexlab{b}}.

\bibitem[Zhao et~al.(2026)Zhao, Li, Yu, Guo, and Dong]{zhao}
Zhao, P., Li, X., Yu, X., Guo, W., and Dong, Z.
\newblock How does {mHC} use its residual streams? {S}elective routing and
  near-identity mixing.
\newblock \emph{arXiv preprint arXiv:2609.05309}, 2026.

\bibitem[Zhou et~al.(2025)Zhou, Wu, Jiang, Obeid, and Lan]{valueres}
Zhou, Z., Wu, T., Jiang, Z., Obeid, F., and Lan, Z.
\newblock Value residual learning.
\newblock In \emph{Proceedings of the 63rd Annual Meeting of the Association
  for Computational Linguistics (Volume 1: Long Papers)}, 2025.
\newblock arXiv:2410.17897.

\bibitem[Zhu et~al.(2025)Zhu, Huang, Huang, Zeng, Mao, Wu, Min, and Zhou]{zhu}
Zhu, D., Huang, H., Huang, Z., Zeng, Y., Mao, Y., Wu, B., Min, Q., and Zhou, X.
\newblock {H}yper-{C}onnections.
\newblock In \emph{International Conference on Learning Representations}, 2025.
\newblock arXiv:2409.19606.

\end{thebibliography}
